%% file: main.tex
\documentclass[10pt,logo,copyright]{giga-report}
\input{packages}
\input{metadata}
\begin{document}
\maketitle
\input{sec/0_abstract}
\abscontent
\input{fig/teaser}
\input{sec/1_intro}
\input{sec/2_related_work}
\input{sec/3_method}
\input{sec/4_experiments}
\input{sec/5_conclusion}
\FloatBarrier
\clearpage
\bibliographystyle{ieeenat_fullname}
\bibliography{main}
\input{sec/6_llm_usage}
\clearpage
\section*{Supplementary Material}
\input{sec/X_suppl}

\end{document}

%% file: packages.tex
\usepackage[numbers,sort&compress,square]{natbib}
\usepackage{array,multirow,placeins,mathtools}
\usepackage{float}
\definecolor{cvprblue}{HTML}{003399}
\newcommand{\E}{\mathbb{E}}

%% file: metadata.tex
\title{UniDriveDreamer2: Geometry-Guided Dual-Stream Diffusion for Joint Driving Video and LiDAR Generation}
\author{
\normalfont\fontsize{9}{12}\selectfont
\mbox{Ziang Cui\textsuperscript{1,2}}, \mbox{Zichuan Zhang\textsuperscript{1}}, \mbox{Jiagang Zhu\textsuperscript{1}}, \mbox{Ang Li\textsuperscript{1}}, \mbox{Tingdong Yu\textsuperscript{1}}, \mbox{Guosheng Zhao\textsuperscript{1,3}}, \mbox{Chaojun Ni\textsuperscript{1,2}}, \mbox{Xiaofeng Wang\textsuperscript{1,3}}, \mbox{Jiming Mao\textsuperscript{1}}, \mbox{Guan Huang\textsuperscript{1}}, \mbox{Weilong Hu\textsuperscript{4}}, \mbox{Xiansong Fei\textsuperscript{4}}, \mbox{Xiaoqi Jiang\textsuperscript{4}}, \mbox{Xue Xia\textsuperscript{4}}, \mbox{Zheng Zhu\textsuperscript{1,*}}\\
\normalfont\fontsize{8}{10}\selectfont
\textsuperscript{1}\,GigaAI\quad
\textsuperscript{2}\,Peking University\\
\textsuperscript{3}\,Tsinghua University\quad
\textsuperscript{4}\,Chery International
}
\correspondingauthor{Zheng Zhu}
\hypersetup{pdftitle={UniDriveDreamer2: Geometry-Guided Dual-Stream Diffusion for Joint Driving Video and LiDAR Generation},pdfauthor={Ziang Cui, Zichuan Zhang, Jiagang Zhu, Ang Li, Tingdong Yu, Guosheng Zhao, Chaojun Ni, Xiaofeng Wang, Jiming Mao, Guan Huang, Weilong Hu, Xiansong Fei, Xiaoqi Jiang, Xue Xia, Zheng Zhu}}
\renewcommand{\today}{11 December 2026}

%% file: sec/0_abstract.tex
\begin{abstract}
Recent advances in multimodal driving generation enable controllable synthesis of RGB videos and LiDAR sequences. However, maintaining cross-modal geometric agreement while preserving fine LiDAR structure remains challenging. In this paper, we propose \mbox{UniDriveDreamer2}, a geometry-guided dual-stream diffusion framework that jointly generates multi-view RGB videos and LiDAR sequences from a first-frame RGB--LiDAR reference, layout conditions, and ego motion. The framework comprises separate RGB and LiDAR diffusion transformers linked by bidirectional bridges. The RGB branch combines history conditioning with cross-view attention for temporal and surround-view consistency. The LiDAR branch couples metric BEV voxels with a ray-aware temporal VAE and surface--ray decoding to recover sub-voxel geometry and scan structure, while semantic and height-aware layouts provide precise object control. Calibrated projection, depth-guided feature selection, and shared geometric supervision align the two streams during denoising. Furthermore, we conduct extensive experiments on nuScenes and Waymo. Specifically, on nuScenes, \mbox{UniDriveDreamer2} reduces FID, FVD, JSD, and MMD by 6.41\%, 9.88\%, 28.21\%, and 33.33\%, respectively, relative to UniDriveDreamer, while maintaining strong RGB--LiDAR consistency. Our jointly generated data further improve downstream mAP and NDS by 0.31 and 0.16 percentage points, respectively.
\end{abstract}

%% file: fig/teaser.tex
\begin{center}
\begin{minipage}{\textwidth}
  \centering
  \includegraphics[width=\linewidth]{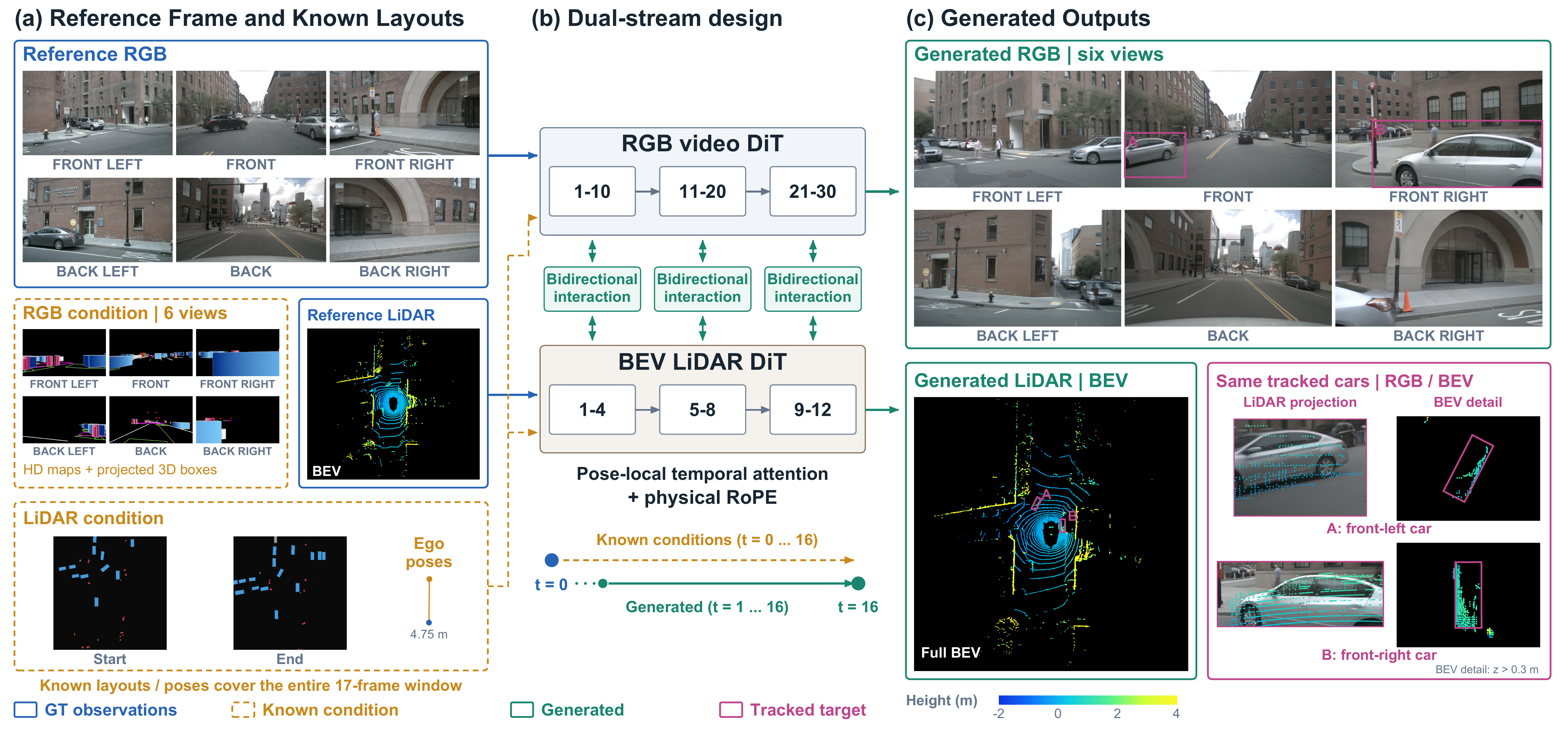}
  \captionsetup{hypcap=false}
  \captionof{figure}{\textbf{Task and dual-stream design.} (a) RGB and LiDAR reference frames and layout conditions form the inputs. (b) Dual-stream diffusion transformers (DiTs) exchange features through three bidirectional bridges to generate 16 future RGB--LiDAR frame pairs. (c) Generated RGB views and LiDAR point clouds are shown with LiDAR-to-RGB projections illustrating cross-modal correspondence.}
  \label{fig:teaser}
  \captionsetup{hypcap=true}
\end{minipage}
\end{center}

%% file: sec/1_intro.tex
\section{Introduction}
Driving scene generation synthesizes sensor observations under editable road layouts and traffic configurations. Diffusion models have advanced controllable multi-view video~\cite{drivedreamer,magicdrive,drivewm,panacea,magicdrivev2} and LiDAR synthesis~\cite{lidargen,r2dm,lidm,rangeldm,lidardm}, supporting data augmentation and rare-scenario simulation. Joint RGB--LiDAR generation~\cite{bevworld,holodrive,uniscene,genesis,omnigen,udd} must additionally make both outputs describe the same evolving 3D scene. Vehicle locations, extents, and motion should agree in images and point clouds, making cross-modal correspondence central to the generative model.

Existing joint models coordinate the modalities in different ways. UniScene~\cite{uniscene} uses generated semantic occupancy to guide video and LiDAR synthesis. Genesis~\cite{genesis} lifts RGB video outputs into bird's-eye-view (BEV) features to condition LiDAR generation. UniDriveDreamer~\cite{udd} calibrates latent statistics through Unified Latent Anchoring and mixes modality tokens in a shared transformer. These strategies share scene structure or modality features, but shared representations alone do not determine which image features correspond to particular LiDAR returns. RGB features follow perspective rays, while LiDAR features occupy metric 3D locations. Multiple depths along a ray, multiple heights in a BEV column, and occlusion make feature associations ambiguous. Without explicitly accounting for depth, height, and visibility during feature exchange, image evidence can be transferred to incompatible 3D locations, weakening RGB--LiDAR alignment and blurring fine LiDAR geometry. This motivates geometry-guided bidirectional interaction between modality-specific denoisers.

We propose \mbox{UniDriveDreamer2}, a geometry-guided dual-stream diffusion framework (Fig.~\ref{fig:teaser}). Separate diffusion transformers (DiTs) retain their native attention and reference paths. Three bidirectional bridges use calibrated projection and reverse indexing to connect RGB and BEV candidates, while depth guidance weights geometrically compatible features. A null option handles unsupported candidates. Shared depth, height, and visibility supervision grounds the learned correspondences. Both streams refine appearance and geometry during denoising.

Our LiDAR branch uses metric BEV voxels to align layout conditions with 3D geometry. A ray-aware variational autoencoder (VAE) and surface--ray decoding recover sub-voxel detail and scan structure. Semantic and explicit height conditioning distinguish objects with similar BEV footprints, while pose-aligned temporal interaction and physical rotary position embeddings (RoPE) align local geometry across frames under ego motion.

Our RGB branch conditions video generation on the first frame through a dedicated history path. Same-time ring cross-view attention (CVA) links neighboring cameras for consistent six-view generation.

Our setting is \emph{layout- and trajectory-conditioned sensor generation}: future maps, object layouts, and ego poses are supplied at inference. Quantitative experiments use nuScenes~\cite{nuscenes}, while Waymo~\cite{waymo} provides supplementary LiDAR visualization with denser observations.

Our main contributions are:
\begin{itemize}
    \item We couple modality-specific diffusion branches with pose-aligned temporal interaction, physical RoPE, and geometry-guided bidirectional bridges to improve temporal and RGB--LiDAR consistency.
    \item We recover sub-voxel LiDAR geometry and scan structure through ray-aware VAE learning and surface--ray decoding, combining BEV alignment with ray-based sensing. Semantic/height conditioning distinguishes objects with similar footprints.
    \item We outperform UniDriveDreamer~\cite{udd} on nuScenes, reducing FID, FVD, JSD, and MMD by 6.41\%, 9.88\%, 28.21\%, and 33.33\%, respectively, with strong RGB--LiDAR consistency. Our generated data improve downstream mAP and NDS by 0.31 and 0.16 percentage points.
\end{itemize}

%% file: sec/2_related_work.tex
\section{Related Work}
\paragraph{Controllable driving image and video generation.}
Diffusion models~\cite{ddpm,videodiffusion}, latent diffusion~\cite{ldm}, diffusion transformers~\cite{dit}, and spatial conditioning~\cite{controlnet} underpin controllable synthesis. DriveDreamer~\cite{drivedreamer} and MagicDrive~\cite{magicdrive} incorporate driving layouts; Drive-WM~\cite{drivewm}, Panacea~\cite{panacea}, and DrivingDiffusion~\cite{drivingdiffusion} generate multi-view videos. Vista~\cite{vista}, MagicDrive-V2~\cite{magicdrivev2}, UniMLVG~\cite{unimlvg}, and MaskGWM~\cite{maskgwm} study longer sequences, control, and generalization. DriveGen3D~\cite{drivegen3d} couples controllable video diffusion with feed-forward 3D reconstruction, while ReconDreamer-RL~\cite{recondreamerrl} uses diffusion-based scene reconstruction for closed-loop reinforcement learning. RiskMV-DPO~\cite{riskmv} targets risk-controlled scenarios and AutoAWG~\cite{autoawg} adverse weather. MeRoPE~\cite{merope} encodes metric camera motion in video attention, whereas our temporal operator aligns BEV neighborhoods using ego poses. We adapt a Helios-style~\cite{helios} history-conditioned video branch to six views, using video representations developed in models such as Wan~\cite{wan}. Beyond driving, GigaWorld-Policy~\cite{gigaworldpolicy} couples action prediction with action-conditioned video generation for robot policy learning.

\paragraph{LiDAR generation and temporal world modeling.}
Early generative LiDAR models~\cite{lidarvae}, LiDARGen~\cite{lidargen}, and R2DM~\cite{r2dm} use range-based representations. LiDM~\cite{lidm} incorporates scan geometry in latent encoding, RangeLDM~\cite{rangeldm} enables efficient latent generation, and UltraLiDAR~\cite{ultralidar} learns discrete codes. LidarDM~\cite{lidardm} separates scene generation from sensor ray casting. Range images preserve angular scan organization; voxels simplify metric layout alignment. We combine a voxel VAE~\cite{vae} with first-hit ray supervision and surface--ray decoding. Copilot4D~\cite{copilot4d}, LiDARCrafter~\cite{lidarcrafter}, and DriveLiDAR4D~\cite{drivelidar4d} model temporal point clouds; LaGen~\cite{lagen} generates autoregressively from an initial sweep and boxes, and GEM~\cite{gemlidar} uses deformable Mamba. T2LDM++~\cite{t2ldm} supports multiple controls, while LiFi~\cite{lifi} generates LiDAR from observed images. Our OpenDWM-derived~\cite{opendwm} branch adds pose-aligned local interaction, rotary encoding~\cite{roformer} of metric coordinates, and semantic/height conditioning.

\paragraph{Joint RGB--LiDAR generation.}
BEVWorld~\cite{bevworld} models scene-level BEV latents, UniScene~\cite{uniscene} generates sensors from occupancy, and OmniGen~\cite{omnigen} uses a unified multimodal BEV autoencoder. Genesis~\cite{genesis} lifts RGB video outputs into BEV features to condition a separate LiDAR generator, coupling the modalities through image-to-LiDAR guidance. Drive-Cascade~\cite{drivecascade} synthesizes video and LiDAR from generated dynamic occupancy. InfiniVerse~\cite{infiniverse} alternates occupancy extension and video refinement, with LiDAR downsampled from occupancy. Cosmos-Drive-Dreams~\cite{cosmosdrive} generates LiDAR from maps and RGB images.

HoloDrive~\cite{holodrive} exchanges camera and BEV features with depth supervision and temporal modeling. UniDriveDreamer~\cite{udd} calibrates modality latents through Unified Latent Anchoring and processes their tokens in a shared transformer. BehaviorWorldGen~\cite{behaviorworldgen} couples behavior-controlled traffic rollouts with joint multi-view RGB and LiDAR range-map generation. Kou~\cite{kou2026videolidar} combines RGB--LiDAR diffusion with projection-guided denoising, recoverable state constraints, and failure-aware counterfactual editing. Our separate transformers preserve modality-specific normalizations and attention. We combine pose-aware temporal interaction with height hypotheses, depth-guided selection, visibility supervision, and a null option.

%% file: sec/3_method.tex
\section{Method}
\label{sec:method}
\subsection{Task Overview}
\label{sec:task}
\begin{figure}[t]
 \centering
 \includegraphics[width=\textwidth]{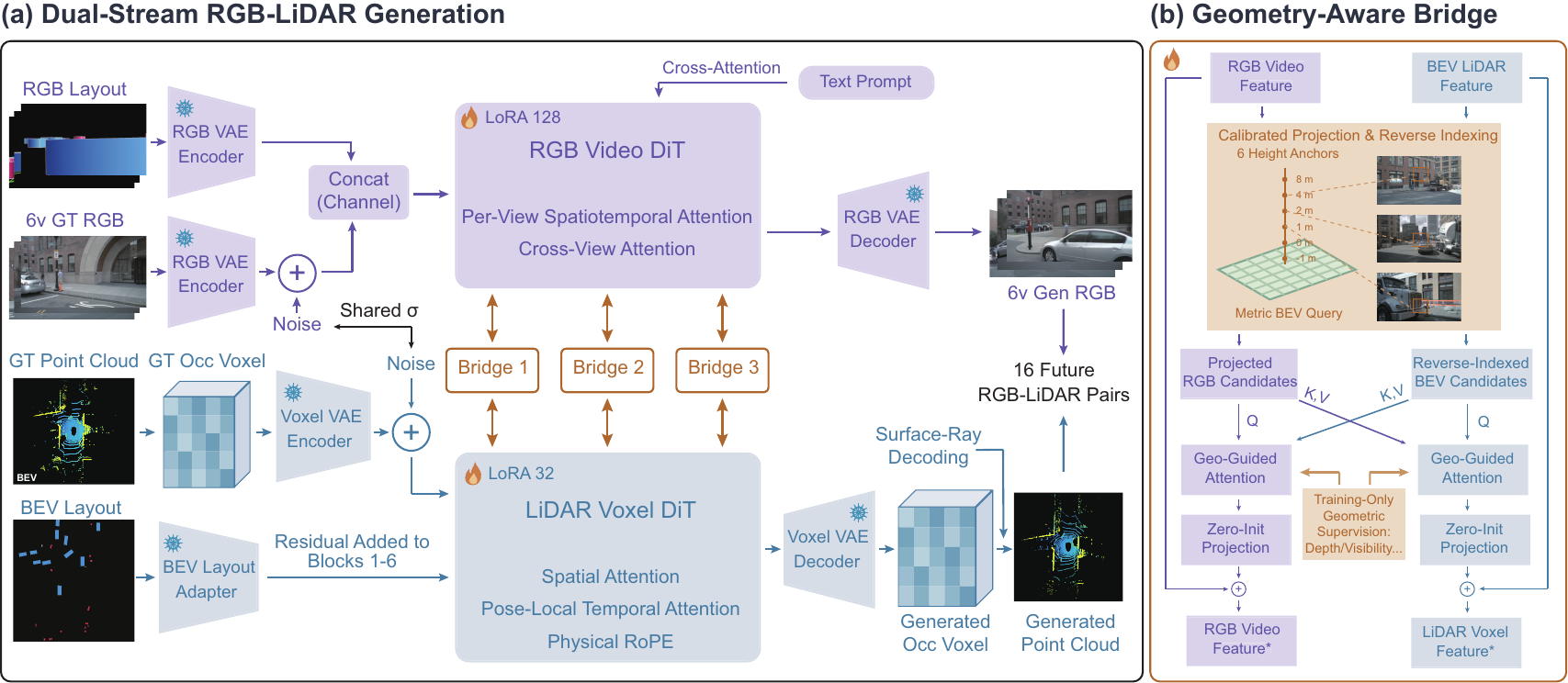}
 \caption{\textbf{Overview of the dual-stream RGB--LiDAR generation framework.} \textbf{(a)} Conditioned on one observed sensor pair, layouts, calibration, ego poses, and text, two DiTs jointly generate six-view RGB video and LiDAR occupancy for 16 future timesteps. Sampling uses a shared noise level with independent noise, RGB history conditioning, and a clamped first LiDAR latent. Frozen VAEs encode and decode each modality; LoRA adapters and three bidirectional bridges are trained. \textbf{(b)} Calibrated projection and reverse indexing construct cross-modal candidates. RGB and BEV queries aggregate candidate features through depth-guided sparse attention and zero-initialized residual projections. Geometric supervision is used only during training, without future ground-truth sensor inputs at inference.}
 \label{fig:architecture}
\end{figure}

Let $I_t=\{I_t^v\}_{v=1}^{6}$ denote surround-view RGB images and $P_t$ a LiDAR sweep. Given the first sensor pair and known scene conditions, we generate 16 future sensor pairs:
\begin{equation}
 p_\theta(I_{1:16},P_{1:16}\mid I_0,P_0,\mathcal C_{0:16}).
 \label{eq:task}
\end{equation}
The conditions $\mathcal C$ comprise high-definition (HD) maps, 3D boxes, ego poses, sensor calibration, and available text descriptions. Future layouts and trajectories are provided at inference; future RGB and LiDAR observations serve only as training targets. As shown in Fig.~\ref{fig:architecture}, two branches retain modality-specific VAEs and latent spaces, while bidirectional bridges coordinate appearance and geometry.

\subsection{RGB Branch}
\label{sec:rgb}
\paragraph{RGB VAE and Layout Conditioning.}
Each camera view is generated at $768\!\times\!432$ resolution. A frozen causal video VAE independently encodes each view, using bottom padding to 448 pixels for compatibility; decoded images are cropped to the valid height. A 17-frame sequence is compressed into five latent time slots, with 48 latent channels per view. This preserves the pretrained video representation while keeping camera identities explicit.

Maps and 3D boxes are rendered into each camera using its calibration, then encoded by the same RGB VAE. Their latents are concatenated channel-wise with noisy video latents before token projection. The initial RGB frame is supplied through the history path, and text descriptions enter through cross-attention. Projected layouts specify scene structure, while the reference frame anchors appearance.

\paragraph{Helios-style DiT and Cross-view Attention.}
We use a 30-block Helios-style video DiT~\cite{helios}. Native spatiotemporal attention operates independently within each camera stream. Same-time ring cross-view attention (CVA) exchanges features between neighboring cameras, complementing temporal modeling with surround-view consistency. Noise-level and view embeddings modulate the blocks. At the fusion depths, only current-window tokens are exposed to the LiDAR branch; history features retain their native path. A velocity head predicts RGB latent updates, followed by independent VAE decoding for each view. During joint adaptation, inherited CVA and backbone weights remain frozen, with low-rank adaptation (LoRA)~\cite{lora} adapting the RGB branch.

\subsection{LiDAR Branch}
\label{sec:lidar}
\paragraph{BEV Voxel Representation.}
\label{sec:representation}
Range images preserve angular scan organization, but object footprints vary with distance and depth errors at occlusion boundaries can displace reconstructed points~\cite{r2dm,lidm,rangercnn}. A metric BEV grid provides consistent spatial scale and a common coordinate system for layouts and sensor geometry~\cite{ultralidar,opendwm}. Cell offsets have a known metric extent, and ego poses align temporal neighborhoods in Cartesian space.

We represent each sweep as an observed-return mask $O_t\in\{0,1\}^{96\times640\times640}$, with height bins arranged as channels over the BEV plane. The horizontal region is $[-51.2,51.2)^2$\,m with 0.16\,m pitch; 96 nonuniform vertical bins cover $[-2,10)$\,m and allocate finer resolution around road users. A zero indicates no observed return, rather than verified empty space.

The main limitation is that binary occupancy merges all LiDAR returns within a voxel, discarding their count and sub-voxel positions. Our surface-ray decoder mitigates this loss by fitting local surfaces and intersecting sensor rays to recover continuous point locations and potentially multiple returns within each occupied voxel.

\paragraph{LiDAR VAE and Layout Conditioning.}
We adapt a Wan-style causal VAE~\cite{wan} to the voxel sequence, using spatial and temporal compression factors of eight and four. Its 32-channel latent has shape $[32,5,80,80]$ for a 17-frame window. The VAE decoder outputs occupancy logits $\ell_t$, with probabilities $p_t=\operatorname{sigmoid}(\ell_t)$. A separate thresholding step recovers binary occupancy, $\hat O_t(v)=\mathbf{1}[\ell_t(v)>\tau]$, with logit threshold $\tau$. Voxel reconstruction combines binary cross-entropy (BCE), Dice overlap, BEV projection, and radial-density losses with Kullback--Leibler (KL) regularization. The complete VAE objective is
\begin{equation}
 \begin{aligned}
 \mathcal L_{\mathrm{VAE}}={}&\mathcal L_{\mathrm{BCE}}+0.25\mathcal L_{\mathrm{Dice}}
 +0.1\mathcal L_{\mathrm{BEV}}\\
 &+0.05\mathcal L_{\mathrm{dens}}+\lambda_r\mathcal L_{\mathrm{ray3D}}
 +\lambda_{\mathrm{KL}}\mathcal L_{\mathrm{KL}}.
 \end{aligned}
 \label{eq:vae}
\end{equation}
Here, $\lambda_r$ and $\lambda_{\mathrm{KL}}$ balance ray consistency and latent regularization. With decoded occupancy probabilities $p$, the first-hit ray term is
\begin{equation}
 \mathcal L_{\mathrm{ray3D}}=
 \E_r\!\left[-\log p_{v_{n_r}}-\sum_{a<n_r}\log(1-p_{v_a})\right],
 \label{eq:ray3d}
\end{equation}
where $(v_1,\ldots,v_{n_r})$ follows an observed ray to its first occupied target cell. The loss supports the terminal return and suppresses premature occupancy; cells behind the hit and unobserved directions are not assigned synthetic free-space labels. The VAE remains frozen during diffusion training.

\label{sec:conditioning}
For layout control, we replace OpenDWM's six rendered condition channels~\cite{opendwm} with a 21-channel tensor on the same metric grid: ten semantic masks, four map masks, two box bottom/top heights, two heading components, and three validity channels. Semantic channels separate object groups, while explicit heights distinguish vertical extents that similar XY footprints cannot resolve, such as sedans and SUVs. Causal temporal compression aligns 17 layouts with the five latent slots. A spatial adapter produces additive condition features for the first six LiDAR DiT blocks. This LiDAR-specific input complements the RGB branch's rendered-layout conditioning.

\paragraph{LiDAR DiT and Decoding Strategy.}
A 12-block DiT combines spatial attention with pose-aligned local temporal interaction and physical rotary encoding, detailed in Sec.~\ref{sec:fusion}. The first LiDAR latent anchors the reference, and a velocity head predicts future updates. After denoising, the VAE decoder produces voxel occupancy logits.

To recover continuous point locations, we fit local planes by principal component analysis (PCA) of predicted occupied cell centers and intersect them with nominal sensor rays. For plane center $\mu_v$, normal $n_v$, sensor origin $o$, and ray direction $d_r$,
\begin{equation}
 \hat p_{v,r}=o+\frac{n_v^\top(\mu_v-o)}{n_v^\top d_r}\,d_r.
 \label{eq:plane}
\end{equation}
Valid forward intersections inside the source cell are retained. If no valid intersection exists but a nominal ray traverses the cell, we use the point on an in-cell ray segment closest to the cell center; only cells without a traversing ray fall back to their centers. This recovers sub-voxel geometry and scan structure while preserving the occupied-cell set.

\subsection{Cross-modal Fusion}
\label{sec:fusion}
\paragraph{Geometry-aware Temporal and Cross-modal Interaction.}
\label{sec:temporal}
Ego motion changes the correspondence between BEV tokens over time. We map each LiDAR query through the relative ego pose and gather a local $3\!\times\!3$ neighborhood in each source latent frame. Physical RoPE~\cite{roformer} encodes actual time and scene-frame XY coordinates, rather than only grid indices:
\begin{equation}
 \alpha_{ij}=\operatorname{softmax}_{j\in\mathcal N(i)}
 \frac{[R(c_i)q_i]^\top R(c_j)k_j}{\sqrt{d_h}},
 \label{eq:physical_rope}
\end{equation}
where $d_h$ is the per-head dimension of query and key , $c_i=(\tau_i,x_i,y_i)$, and $\mathcal N(i)$ denotes the pose-aligned neighborhood. This keeps attention local in physical space while retaining native spatial encoding. Compensating for ego motion aligns local scene neighborhoods across frames and facilitates temporally consistent feature aggregation.

\label{sec:bridge}
Three bidirectional bridges connect matched depths of the two DiTs. Geometry descriptors encode RGB ray origins/directions, view identity, and time, together with LiDAR BEV positions and time. They augment queries and keys while values carry source features. Both directions read the same pre-update features and use zero-initialized residual projections, preserving the pretrained branches at initialization. RGB history bypasses fusion, and interaction is restricted to matched latent time slots.

For bidirectional transfer, calibration projects multiple height candidates from each BEV column into camera features. These projection links define the RGB candidates for BEV queries; reverse indexing of the same links retrieves the BEV candidates for RGB queries. Both directions use depth-guided sparse attention over these candidates, with a noise-conditioned depth distribution favoring geometrically compatible associations. In RGB-to-LiDAR aggregation, views are combined at each height before pooling across heights, preserving vertical alternatives during alignment. A null option handles unsupported candidates.

\paragraph{Joint Objectives and Generation.}
\label{sec:objectives}
We follow a flow-matching formulation~\cite{flowmatching}. Both branches share the noise level $\sigma$ while drawing independent Gaussian noise:
\begin{equation}
 z^m_\sigma=(1-\sigma)z^m+\sigma\epsilon_m,
 \qquad m\in\{R,L\}.
 \label{eq:flow}
\end{equation}
The RGB loss supervises velocity against $\epsilon_R-z^R$; the LiDAR loss uses bounded noise-dependent weighting on clean-latent reconstruction. Geometry supervision complements these objectives:
\begin{equation}
 \begin{aligned}
 \mathcal L={}&\mathcal L_R+\mathcal L_L+\lambda_d\mathcal L_d+\lambda_h\mathcal L_h\\
 &+\lambda_v\mathcal L_v+\lambda_s\mathcal L_{\mathrm{surf}}.
 \end{aligned}
 \label{eq:joint}
\end{equation}
Observed geometry provides shared depth and observed-height supervision for both attention directions. Visibility is supervised through the depth cumulative distribution function (CDF). The surface term propagates through the frozen LiDAR decoder, favoring occupied returns and free samples before them; it complements the VAE's first-hit objective.

Joint optimization updates the bridges, geometry heads, and branch LoRA adapters while keeping both VAEs and inherited backbone/CVA weights frozen. Inference denoises the two latent streams on a shared noise schedule, then decodes RGB views and LiDAR points. Geometric supervision is training-only; inference uses the reference pair and conditions, without future ground-truth sensor inputs.

%% file: sec/4_experiments.tex
\section{Experiments}
\label{sec:experiments}
\subsection{Experimental Setup}
\paragraph{Data and inputs.}
We use nuScenes~\cite{nuscenes} for quantitative evaluation and Waymo~\cite{waymo} primarily for qualitative LiDAR inspection with denser scans. The nuScenes LiDAR corpus contains 698 training and 149 validation scenes; the aligned RGB--LiDAR subset contains 4,429 training and 906 validation windows. Each window contains one observed frame and 16 future frames, conditioned on maps, 3D boxes, and ego poses. The updated RGB branch generates six views at $768\!\times\!432$ pixels. LiDAR uses a $640\!\times\!640$ BEV grid with 0.16\,m horizontal pitch, covering $[-51.2,51.2)^2$\,m; 96 nonuniform height bins cover $[-2,10)$\,m.

\paragraph{Evaluation.}
We report Fr\'echet Inception Distance (FID)~\cite{fid} and Fr\'echet Video Distance (FVD)~\cite{fvd} for video generation. Following LidarDM~\cite{lidardm}, we evaluate LiDAR generation using Jensen--Shannon distance (JSD) and maximum mean discrepancy (MMD) on BEV histograms, reporting MMD scaled by $10^4$. We additionally report symmetric unsquared Chamfer distance (CD, meters) and point F1. Fixed nuScenes scene/frame lists and sampling seeds are shared within each controlled comparison. Short-window evaluation uses a ground-truth (GT) first frame; autoregressive (AR) evaluation feeds back generated references. Geometric scores exclude the conditioned first frame. Table~\ref{tab:generation_summary} summarizes our results and published nuScenes scores under their respective protocols.

\input{tables/generation_summary}

\subsection{Main Results}
\begin{figure}[htbp]
\centering
\includegraphics[width=\textwidth]{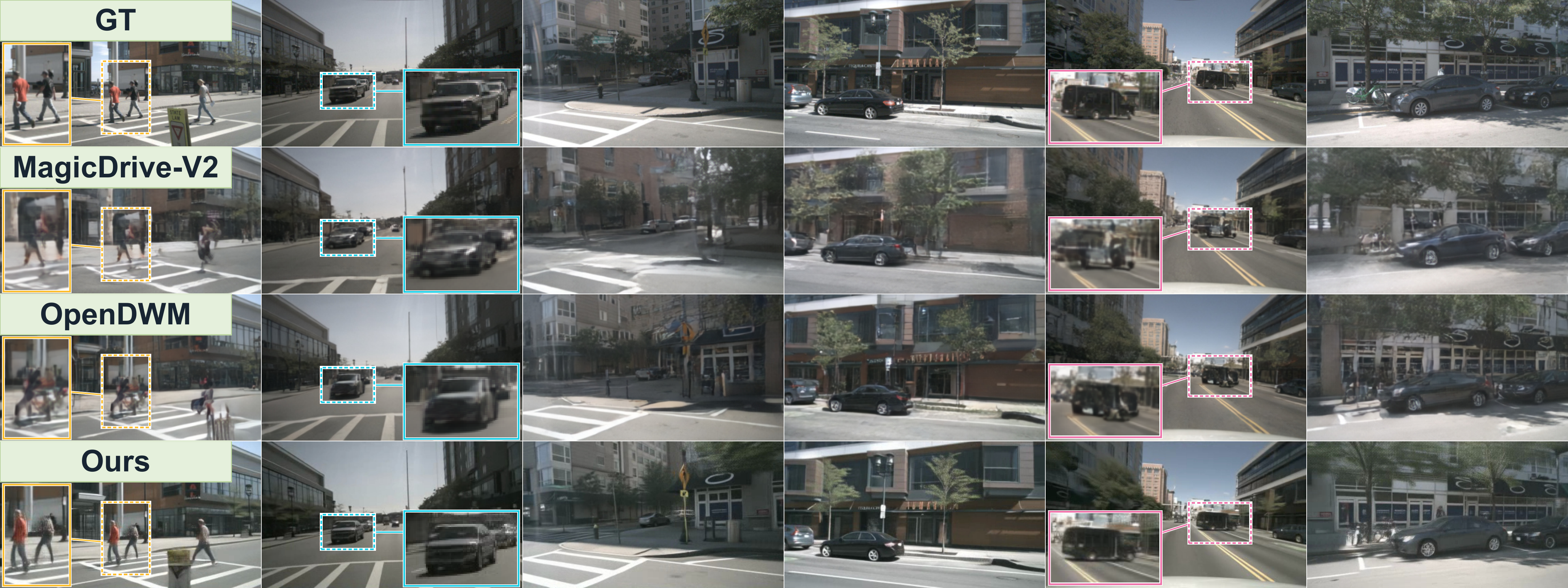}
\caption{Six-view RGB generation on nuScenes scene-0521 at future step 32. Columns show front-left, front, front-right, back-left, back, and back-right views. Colored boxes mark regions enlarged in the image insets.}
\label{fig:video_generation}
\end{figure}

\paragraph{Video Generation.}
We assess multi-view video quality using FID and FVD. Figure~\ref{fig:video_generation} compares our RGB branch with MagicDrive-V2~\cite{magicdrivev2} and OpenDWM~\cite{opendwm} at the same future frame on scene-0521. Our model achieves an FID of 2.63 and an FVD of 10.31 (Table~\ref{tab:generation_summary}). The visual comparison shows that our model generates sharper images and preserves vehicle shapes without obvious deformation. The pedestrian close-ups further show plausible body proportions and poses, demonstrating its ability to synthesize challenging non-rigid subjects.

\begin{figure}[htbp]
\centering
\includegraphics[width=\linewidth]{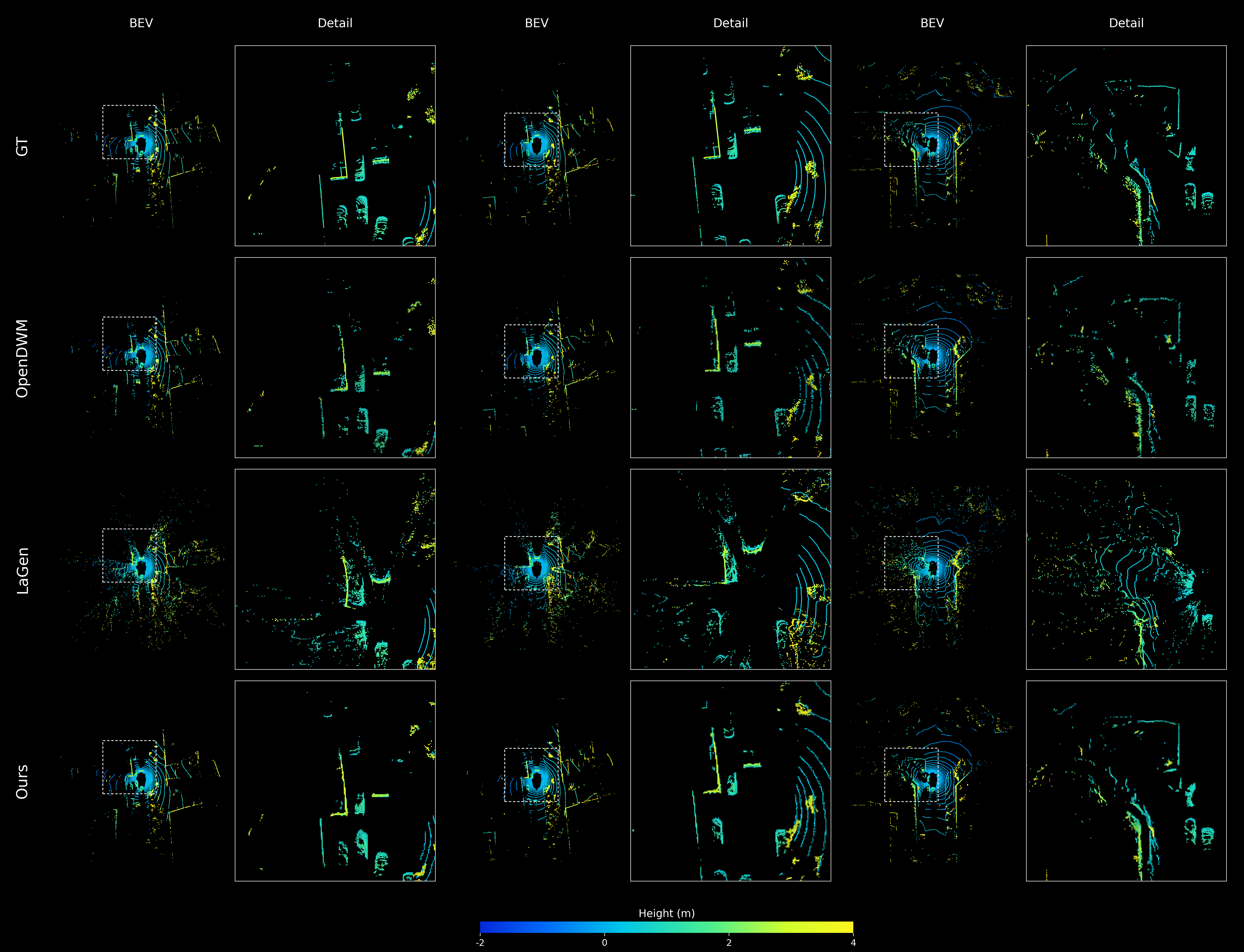}
\caption{LiDAR generation on three nuScenes scenes. Rows show ground truth (GT), OpenDWM, LaGen, and ours. Each scene includes full BEV and fixed detail views. Detail views retain $z>0.3$\,m; color denotes height.}
\label{fig:lidar_generation}
\end{figure}

\paragraph{LiDAR Generation.}
Figure~\ref{fig:lidar_generation} compares our generated point clouds with OpenDWM and LaGen on three selected nuScenes targets. The full BEV views show scene layout, while the enlarged regions expose scan structure and object contours. Compared with OpenDWM and LaGen, our model better preserves vehicle shapes and produces clearer, more coherent scan-line patterns.

\begin{figure}[htbp]
\centering
\includegraphics[width=\textwidth]{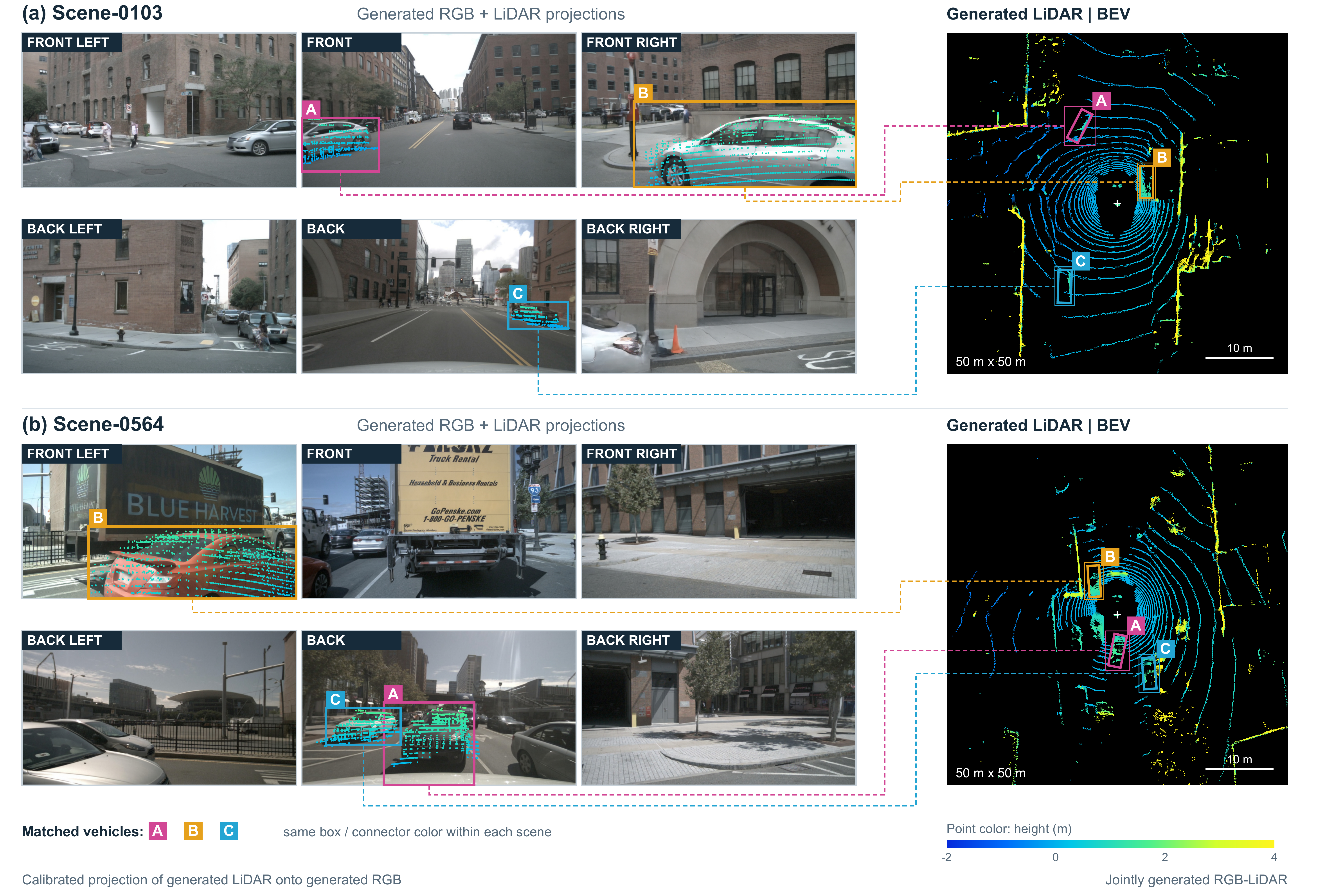}
\caption{Joint RGB--LiDAR generation on scene-0103 and scene-0564. Six generated RGB views (left) accompany a $50\!\times\!50$\,m LiDAR BEV crop (right). Generated points within known vehicle boxes are projected into selected views using calibration and exposure-specific ego poses. Box/connector colors identify matching instances; point color denotes height.}
\label{fig:joint_generation}
\end{figure}

\paragraph{Joint Generation.}
Figure~\ref{fig:joint_generation} visualizes calibrated RGB--LiDAR correspondences on two nuScenes scenes from our test set. RGB and LiDAR are jointly generated from the same initial sensor pair and scene conditions; colored boxes and links identify corresponding vehicle instances. Vehicle locations in the generated LiDAR point clouds closely match those in the RGB images.

\paragraph{Downstream Task Results.}
Following UniDriveDreamer~\cite{udd}, we set LiDAR intensity to zero for both real and generated data and evaluate downstream 3D detection with BEVFusion~\cite{bevfusion}. We train a real-data baseline on 28,130 nuScenes samples and augment the training set with 5,000 jointly generated RGB--LiDAR samples. As shown in Table~\ref{tab:downstream}, the augmented setting achieves 68.02\% mean average precision (mAP) and 70.87\% nuScenes detection score (NDS) on the nuScenes validation set, exceeding the real-only baseline by 0.31 and 0.16 percentage points.

\input{tables/downstream_task}

\subsection{Ablation Study}
\paragraph{Pose-local Attention and Physical RoPE.}
We jointly enable or disable pose-local attention and physical RoPE in the LiDAR branch. Both variants use the same surface--ray decoder with center fallback. Table~\ref{tab:temporal} reports results on generated frames with inference stride 9. The combined design reduces CD from 0.182202 to 0.180014\,m, a 1.20\% reduction, and improves F1 at all three distance thresholds. These components improve local geometric fidelity.

\input{tables/temporal_ablation}

\paragraph{Surface--ray Decoding.}
Using the LiDAR model with pose-local attention and physical RoPE, we compare voxel centers, surface--ray decoding with center fallback, and surface--ray decoding with ray-nearest fallback on the same predicted occupancies. As shown in Table~\ref{tab:decoder}, ray-nearest fallback improves F1@0.1\,m and F1@0.2\,m over voxel centers by 8.75 and 4.63 percentage points and reduces CD by 14.15\%. Compared with center fallback, CD improves by 1.03\,mm and F1@0.2\,m by 0.21 percentage points.

\input{tables/decoder_ablation}

\paragraph{Joint Fusion.}
Table~\ref{tab:joint_fusion} compares independent RGB--LiDAR branches, standard dense fusion, and geometry-aware fusion. Geometry-aware fusion achieves the best results across all three metrics. Relative to dense fusion, it reduces FID from 2.67 to 2.63 and FVD from 10.39 to 10.31, and lowers CD by 0.881\,mm. Compared with independent branches, it reduces FID and FVD by 17.30\% and 23.63\%, respectively, while lowering CD by 0.322\,mm.

\input{tables/joint_fusion_ablation}

\FloatBarrier

%% file: tables/generation_summary.tex
\begin{table}[t]
\caption{Reported nuScenes generation scores, ordered by year of formal publication or latest preprint/release. $\dagger$: UniDriveDreamer Table~1~\cite{udd}; other scores are taken from the cited works. Protocols vary; stated scales are normalized. --: unavailable.}
\label{tab:generation_summary}
\centering
\small
\setlength{\tabcolsep}{4pt}
\renewcommand{\arraystretch}{1.03}
\begin{tabular*}{\textwidth}{@{\extracolsep{\fill}}llcrrrr@{}}
\toprule
Modality & Method & Year & \multicolumn{2}{c}{Camera generation} & \multicolumn{2}{c}{LiDAR generation}\\
\cmidrule(lr){4-5}\cmidrule(l){6-7}
& & & FID$\downarrow$ & FVD$\downarrow$ & $10^4\!\times\!\mathrm{MMD}\downarrow$ & JSD$\downarrow$\\
\midrule
RGB only & MagicDrive~\cite{magicdrive}$^{\dagger}$ & 2024 & 16.20 & -- & -- & --\\
 & Panacea~\cite{panacea}$^{\dagger}$ & 2024 & 16.96 & 139.0 & -- & --\\
 & Drive-WM~\cite{drivewm}$^{\dagger}$ & 2024 & 15.80 & 122.70 & -- & --\\
 & DriveDreamer~\cite{drivedreamer}$^{\dagger}$ & 2024 & 14.90 & 340.80 & -- & --\\
 & DriveDreamer-2~\cite{drivedreamer2}$^{\dagger}$ & 2025 & 11.20 & 55.70 & -- & --\\
 & MagicDrive-V2~\cite{magicdrivev2}$^{\dagger}$ & 2025 & 20.91 & 94.84 & -- & --\\
 & RiskMV-DPO~\cite{riskmv} & 2026 & 15.70 & 87.65 & -- & --\\
 & AutoAWG (first frame)~\cite{autoawg} & 2026 & 6.3 & 51.7 & -- & --\\
 & MeRoPE (9-frame prefix)~\cite{merope} & 2026 & 19.82 & 134.15 & -- & --\\
\midrule
LiDAR only & LiDARVAE~\cite{lidarvae}$^{\dagger}$ & 2019 & -- & -- & 11.0 & --\\
 & LiDARGen~\cite{lidargen}$^{\dagger}$ & 2022 & -- & -- & 19.0 & 0.160\\
 & RangeLDM~\cite{rangeldm}$^{\dagger}$ & 2024 & -- & -- & 1.90 & 0.054\\
 & OpenDWM~\cite{opendwm} & 2025 & -- & -- & 2.21 & 0.0554\\
 & LaGen (v3)~\cite{lagen} & 2026 & -- & -- & 0.11 & 0.0277\\
 & LiFi (RGB-to-LiDAR)~\cite{lifi} & 2026 & -- & -- & 0.278 & 0.0366\\
\midrule
Multimodal & HoloDrive (video)~\cite{holodrive} & 2024 & 13.6 & 103.0 & -- & --\\
 & UniScene~\cite{uniscene}$^{\dagger}$ & 2025 & 6.12 & 70.52 & 1.53 & 0.072\\
 & OmniGen~\cite{omnigen}$^{\dagger}$ & 2025 & 21.01 & -- & 2.94 & 0.105\\
 & Genesis (first frame)~\cite{genesis}$^{\dagger}$ & 2025 & 4.24 & 16.95 & -- & --\\
 & InfiniVerse (RGB + occupancy)~\cite{infiniverse} & 2026 & 6.40 & -- & -- & --\\
 & UniDriveDreamer~\cite{udd}$^{\dagger}$ & 2026 & 2.81 & 11.44 & 0.27 & 0.039\\
\midrule
& \textbf{Ours} & -- & 2.63 & 10.31 & 0.18 & 0.028 \\
\bottomrule
\end{tabular*}
\end{table}

%% file: tables/downstream_task.tex
\begin{table}[tbp]
\caption{Downstream 3D detection with BEVFusion on nuScenes. Scores are percentages.}
\label{tab:downstream}
\centering\small
\setlength{\tabcolsep}{2pt}
\begin{tabular*}{\linewidth}{@{\extracolsep{\fill}}lrrr@{}}
\toprule
Training data & Generated samples & mAP$\uparrow$ & NDS$\uparrow$\\
\midrule
Real only & 0 & $67.71$ & $70.71$\\
Real + generated & 5,000 & $\mathbf{68.02}$ & $\mathbf{70.87}$\\
\bottomrule
\end{tabular*}
\end{table}

%% file: tables/temporal_ablation.tex
\begin{table}[t]
\caption{Ablation of pose-local attention and physical RoPE on 149 nuScenes validation scenes.}
\label{tab:temporal}
\centering
\small
\setlength{\tabcolsep}{5pt}
\begin{tabular*}{\textwidth}{@{\extracolsep{\fill}}lrrrr@{}}
\toprule
Configuration & CD (m)$\downarrow$ & F1@0.1\,m (\%)$\uparrow$ & F1@0.2\,m (\%)$\uparrow$ & F1@0.5\,m (\%)$\uparrow$\\
\midrule
w/o Pose-local Attention + RoPE & $0.182202$ & $57.989$ & $78.677$ & $92.343$\\
w/ Pose-local Attention + RoPE & $\mathbf{0.180014}$ & $\mathbf{58.052}$ & $\mathbf{78.842}$ & $\mathbf{92.489}$\\
\bottomrule
\end{tabular*}
\end{table}

%% file: tables/decoder_ablation.tex
\begin{table}[htbp]
\caption{Decoding strategy ablation on 149 nuScenes validation scenes.}
\label{tab:decoder}
\centering\small
\setlength{\tabcolsep}{2.5pt}
\begin{tabular}{lrrr}
\toprule
Decoder & \shortstack{F1@0.1\,m\\(\%)$\uparrow$} & \shortstack{F1@0.2\,m\\(\%)$\uparrow$} & CD (m)$\downarrow$\\
\midrule
Voxel centers & $49.370$ & $74.414$ & $0.208492$\\
Surface--ray (center) & $58.052$ & $78.842$ & $0.180014$\\
Surface--ray (ray-nearest) & $\mathbf{58.119}$ & $\mathbf{79.048}$ & $\mathbf{0.178985}$\\
\bottomrule
\end{tabular}
\end{table}

%% file: tables/joint_fusion_ablation.tex
\begin{table}[H]
\caption{Joint-generation ablation on 149 nuScenes validation scenes.}
\label{tab:joint_fusion}
\centering\small
\setlength{\tabcolsep}{2pt}
\begin{tabular*}{\linewidth}{@{\extracolsep{\fill}}lrrr@{}}
\toprule
Configuration & FID$\downarrow$ & FVD$\downarrow$ & CD (m)$\downarrow$\\
\midrule
Independent branches & $3.18$ & $13.50$ & $0.178985$\\
Standard joint & $2.67$ & $10.39$ & $0.179544$\\
Geometry-aware joint & $\mathbf{2.63}$ & $\mathbf{10.31}$ & $\mathbf{0.178663}$\\
\bottomrule
\end{tabular*}
\end{table}

%% file: sec/5_conclusion.tex
\section{Conclusion}
In this paper, we presented \mbox{UniDriveDreamer2}, a geometry-guided dual-stream diffusion model for producing paired driving videos and LiDAR sequences from an observed sensor pair and scene conditions. We connect the two denoisers through three bidirectional bridges that construct sparse associations using calibrated projection and reverse indexing. Depth-aware weighting and geometric supervision guide residual feature transfer while preserving each backbone's native processing. In the LiDAR branch, a ray-aware temporal VAE and surface-ray reconstruction restore fine point positions within BEV cells, while semantic and height channels specify object class and vertical extent. Pose-local attention with physical RoPE aligns scene neighborhoods across ego poses. The RGB branch maintains the observed appearance through its history pathway and couples per-view video attention with same-time cross-view exchange to produce coherent surround-view sequences. On nuScenes, \mbox{UniDriveDreamer2} lowers FID, FVD, JSD, and MMD by 6.41\%, 9.88\%, 28.21\%, and 33.33\%, respectively, relative to UniDriveDreamer, while keeping synthesized images and point clouds geometrically aligned. Adding our generated sensor pairs to downstream perception training increases mAP and NDS by 0.31 and 0.16 percentage points, respectively. Together, these results demonstrate the value of geometry-aware multimodal diffusion for controllable sensor synthesis and perception data augmentation.

%% file: sec/6_llm_usage.tex
\section*{LLM Usage Statement}
We used OpenAI Codex to assist with literature discovery and summarization, as well as manuscript drafting and language editing. The reported experimental scores are taken from recorded model evaluations. The authors are responsible for verifying the references, code, figures, results, and scientific claims, and for the final content of the paper.

%% file: sec/X_suppl.tex
\appendix
\setcounter{figure}{0}
\renewcommand{\thefigure}{S\arabic{figure}}
\renewcommand{\theHfigure}{supp.\arabic{figure}}
\setcounter{table}{0}
\renewcommand{\thetable}{S\arabic{table}}
\renewcommand{\theHtable}{supp.\arabic{table}}
\setcounter{equation}{0}
\renewcommand{\theequation}{S\arabic{equation}}
\renewcommand{\theHequation}{supp.\arabic{equation}}
\input{sec/S_architecture}
\input{sec/S_reconstruction}
\FloatBarrier
\clearpage

\input{sec/S_nuscenes_joint}
\clearpage
\input{sec/S_waymo}

%% file: sec/S_architecture.tex
\section{Detailed Model Architecture}
\label{sec:supp_architecture}
We describe the RGB and LiDAR baseline architectures and their integration through bidirectional geometry-aware residual bridges. Both baselines retain their own latent representation, conditioning path, and native attention operations. The joint model exchanges features at matched depths without concatenating the two modalities into a single transformer sequence. Table~\ref{tab:supp_architecture} summarizes the architectural interfaces; tensor dimensions omit the batch axis.

\input{tables/architecture_details}

\subsection{Paired Representations}
A window contains one observed RGB--LiDAR pair and 16 future sensor pairs. Six RGB views are encoded independently, while each LiDAR sweep is voxelized in the ego frame. Calibration and ego poses relate the representations through a common scene reference frame. The two causal VAEs compress 17 observations into five latent slots. Geometry is associated with the causal endpoints $0,4,8,12,16$; these endpoints index the compressed slots, whose temporal receptive fields cover multiple observations. Cross-modal exchange operates only between matched slots.

Each branch retains its own latent scaling. LiDAR latents use channel-wise mean and standard deviation estimated from training data and shared across temporal slots. We do not match their numerical statistics to RGB latents. Instead, branch-specific normalization and learned projections map intermediate features into the bridge space. A shared noise level coordinates the two denoisers, while their Gaussian noise samples remain independent.

\subsection{RGB Baseline Architecture}
\paragraph{Per-view VAE and layout encoding.}
Each camera image has valid resolution $768\times432$. Bottom replication pads it to $768\times448$ before VAE encoding; decoded images are cropped back to the valid region. The causal video VAE yields a $[48,5,28,48]$ latent for each camera. The camera axis remains separate during native RGB processing, preserving the pretrained per-view video representation.

The RGB layout is a three-channel raster image for each camera, containing projected 3D boxes and visible map markings. The raster colors belong to the layout renderer; they are not separate semantic input channels. Boxes are interpolated to each camera's native exposure time and projected using its calibration and ego pose. The six views retain the fixed front-left, front, front-right, back-left, back, and back-right order.

\begin{figure}[p]
\centering
\includegraphics[width=\textwidth,height=0.78\textheight,keepaspectratio]{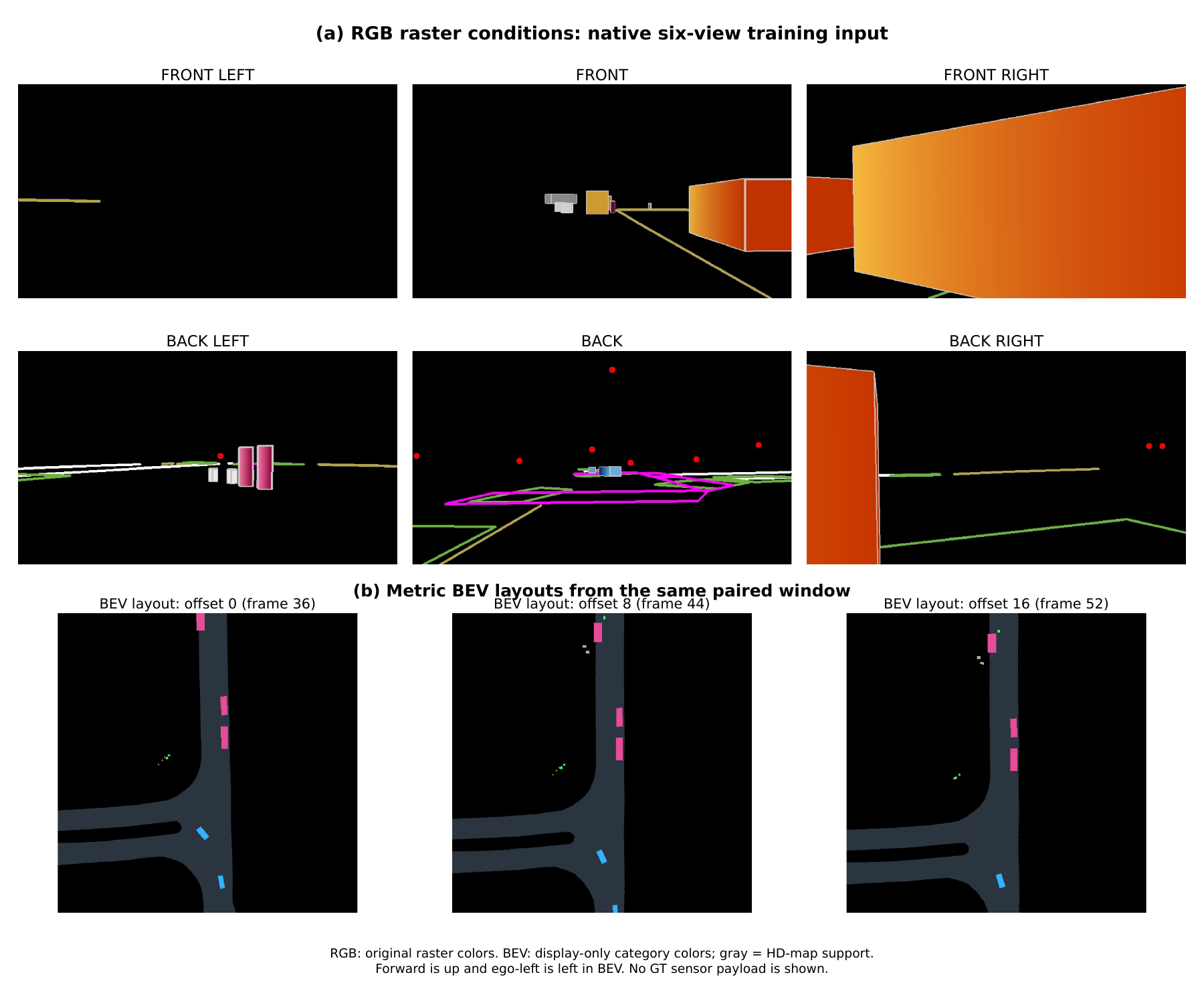}
\caption{Actual conditions from a nuScenes training window, scene-0001, canonical frames 36--52. The upper panels are the original six-view RGB layout rasters at frame 44, before frozen-VAE encoding. The lower panels visualize semantic masks and map support from the corresponding BEV inputs at offsets 0, 8, and 16. BEV category colors are for display only; map support is gray.}
\label{fig:supp_condition_pair}
\end{figure}

The original $768\times432$ layout rasters receive the same bottom padding as RGB images and are encoded by the frozen RGB VAE. Training loads their cached control latents, shaped $[6,48,5,28,48]$ for a paired window, and concatenates them channel-wise with noisy RGB latents before patch embedding. The reference image follows the history path, while text features enter through cross-attention. Figure~\ref{fig:supp_condition_pair} shows the actual pre-encoding layout rasters associated with a training window.

\paragraph{History conditioning and native attention.}
The RGB baseline uses a 30-block Helios-style video DiT with hidden width 3072. Spatial patchification converts each latent frame into a $14\times24$ token grid per view. Each block retains native per-view spatiotemporal attention, text cross-attention, and feed-forward processing, with noise and view embeddings providing modulation. Same-time ring cross-view attention exchanges features with neighboring cameras in the surround-view topology. Camera identities and temporal positions remain explicit during this exchange.

The observed first-frame RGB latent occupies the short-history input. Unused history slots are zero-filled, preserving the native history interface without introducing additional observed images. At bridge locations, current-window features are temporarily packed with explicit time, image-row, camera, and image-column axes. Updated target tokens are then restored to their native per-view order. History tokens bypass all cross-modal bridges and continue through the original RGB path.

\subsection{LiDAR Baseline Architecture}
\paragraph{Voxel representation and temporal VAE.}
The LiDAR input is an observed-return tensor of shape $[96,17,640,640]$. Its XY region is $[-51.2,51.2)^2$\,m with 0.16\,m pitch; 96 nonuniform height bins cover $[-2,10)$\,m. Height is represented by channels over a metric BEV grid. Binary occupancy indicates observed returns, rather than verified free space.

A Wan-style causal VAE compresses spatial dimensions by eight and time by four, producing a $[32,5,80,80]$ latent. Its decoder predicts voxel logits; thresholding is a separate operation. Reconstruction combines occupancy, overlap, BEV projection, radial-density, KL, and first-hit ray objectives. The ray term supports the measured return and suppresses occupancy along the observed pre-hit segment. Unobserved directions and space behind a return receive no synthetic free-space labels. Once integrated with the DiT, the VAE remains frozen.

\paragraph{Semantic and geometric layout pathway.}
The LiDAR condition is assembled directly as a $[17,21,640,640]$ tensor on the metric voxel grid. Table~\ref{tab:supp_condition_channels} lists its exact channel order. Ten object masks cover cars, buses, trucks, construction vehicles, emergency vehicles, other vehicles, pedestrians, two-wheelers, traffic cones, and other obstacles. Four independent polygon masks represent drivable area, road segment, road block, and carpark area; overlapping map layers remain separate.

Box bottom/top values are stored in meters and divided by eight in the loader, without height clipping. The other two geometry channels contain heading sine and cosine. Geometry-valid, map-source-valid, and annotation-time-valid masks describe source availability; they do not encode occupancy or visibility from future sensor returns. Conditions are built from box annotations and maps rather than RGB or LiDAR payloads. The loader checks the channel schema and canonical CAM\_FRONT timestamp before concatenating the four channel groups.

\begin{figure}[p]
\centering
\includegraphics[width=\textwidth,height=0.78\textheight,keepaspectratio]{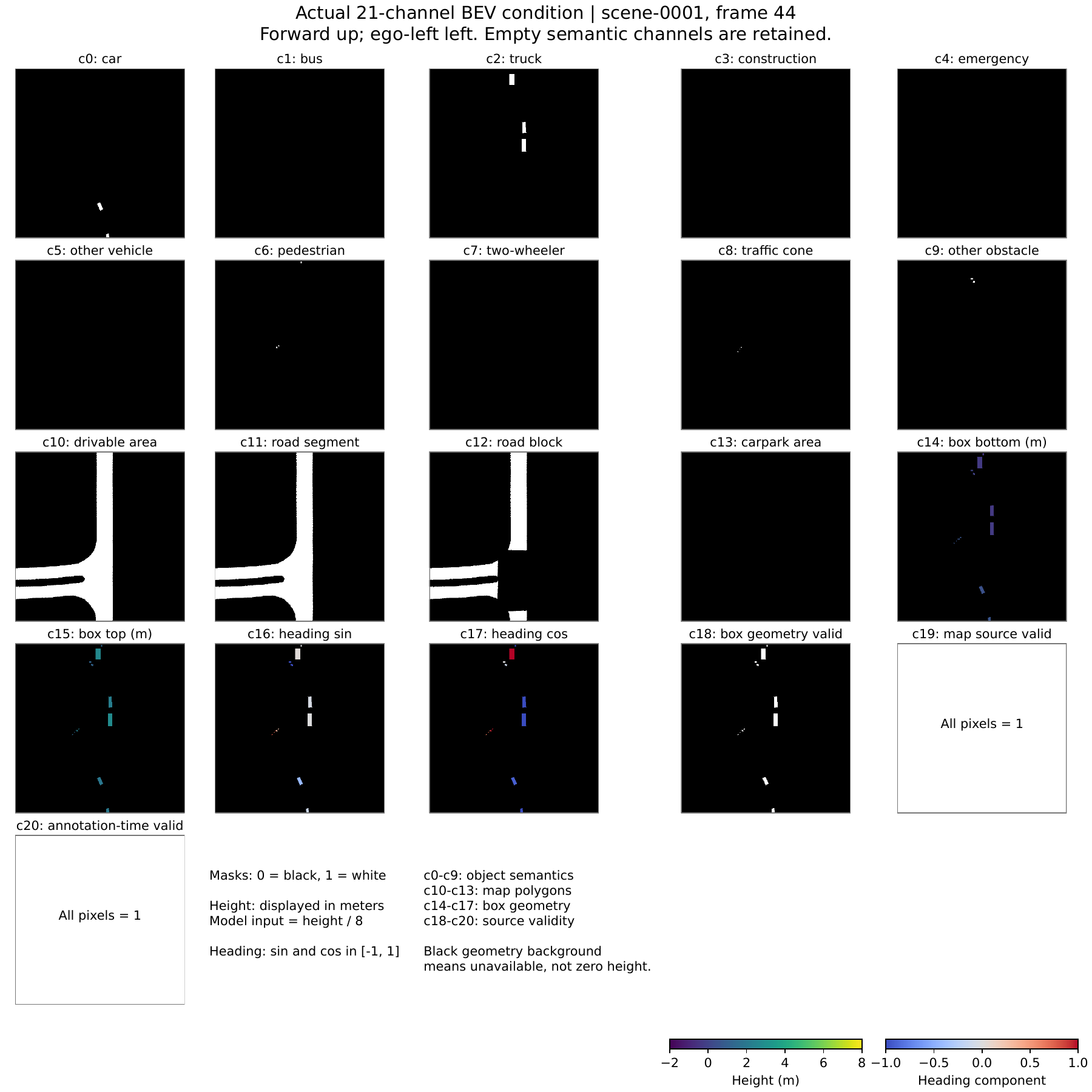}
\caption{All 21 LiDAR condition channels at scene-0001, frame 44, read from the training data source. Empty semantic masks and constant validity masks are retained. Box heights are displayed in meters and divided by eight in the model input. Geometry background is masked by box validity. Forward is up and ego-left is left.}
\label{fig:supp_condition_channels}
\end{figure}

Figure~\ref{fig:supp_condition_pair} presents BEV layouts at offsets 0, 8, and 16 from the same paired window. Figure~\ref{fig:supp_condition_channels} displays all 21 channels at its middle frame, including channels with no active objects. Height colors are shown in meters for interpretation, while the corresponding network inputs are scaled by $1/8$.

\input{tables/condition_channels}

A depthwise causal temporal convolution compresses the 17 layout frames into five slots. It uses a temporal kernel of five, stride four, and four frames of left padding. Its initialization selects the current causal endpoint, while learned coefficients can incorporate preceding conditions. A spatial adapter converts the compressed layouts into additive features injected into LiDAR DiT blocks 1--6. During joint adaptation, window-level layout dropout masks the entire LiDAR condition tensor; the unmasked layout is used for conditional evaluation.

\paragraph{Spatial and pose-local temporal attention.}
The LiDAR DiT has 12 blocks, hidden width 1280, and 20 attention heads. A $2\times2$ spatial patch maps the $80\times80$ latent grid to $40\times40$ tokens per slot. Native spatial attention models within-frame geometry. For temporal attention, each query is transformed through relative ego poses and gathers a fixed $3\times3$ neighborhood in each source latent slot, aligning local scene regions before feature aggregation.

Physical RoPE encodes time and metric XY coordinates in temporal queries and keys, complementing native spatial encoding. This makes the temporal association depend on scene geometry rather than solely on token indices. The first LiDAR latent is clamped to the observed reference and assigned the reference noise state; a velocity head predicts updates for the remaining latent sequence.

\paragraph{Surface-ray reconstruction.}
After VAE decoding and occupancy thresholding, local PCA fits a surface plane to occupied-cell centers. Intersections of nominal sensor rays with that plane recover continuous point locations inside the source voxel. For a valid forward intersection, the surface intersection is retained. Otherwise, a traversing ray contributes the point on its in-cell segment nearest to the voxel center. If no ray traverses the occupied cell, the decoder uses its center. For ray origin $o$, direction $d_r$, and voxel center $c_v$, the nearest-point fallback is
\begin{equation}
 \begin{aligned}
 s^\star&=\operatorname{clip}\!\left(
 \frac{d_r^\top(c_v-o)}{d_r^\top d_r},
 s_{\mathrm{in}},s_{\mathrm{out}}\right),\\
 p^\star&=o+s^\star d_r .
 \end{aligned}
\end{equation}
where $[s_{\mathrm{in}},s_{\mathrm{out}}]$ is the ray segment inside the voxel. Different traversing rays can produce different sub-voxel points, connecting metric occupancy with sensor-ray organization.

\subsection{Bidirectional Geometry-aware Bridges}
\paragraph{Placement and residual interfaces.}
Three bridges connect RGB blocks $(10,20,30)$ to LiDAR blocks $(4,8,12)$. Separate layer normalization and linear projections map the RGB and LiDAR hidden widths to a 512-dimensional space with eight attention heads. Geometric descriptors encode RGB ray origins/directions, camera identity, and time, together with LiDAR BEV positions and time. Fourier features and small MLPs embed these descriptors. Geometry augments queries and keys; values carry source-modality features.

Both directions read the same pre-update RGB and LiDAR features. Their output projections return messages to the original hidden widths and are zero-initialized:
\begin{equation}
 \begin{aligned}
 \widetilde h_R&=h_R+W_R m_{L\rightarrow R},\\
 \widetilde h_L&=h_L+W_L m_{R\rightarrow L}.
 \end{aligned}
\end{equation}
This preserves the initialized branch functions before cross-modal residuals are learned. RGB history is excluded from both candidate construction and residual updates.

\paragraph{Calibrated forward projection.}
Each BEV token represents a vertical column rather than a known 3D point. We therefore query six heights, $(-1,0,1,2,4,8)$\,m, at each column center. Ego poses and calibration project these hypotheses into all six cameras. Projections behind a camera or outside its valid unpadded image region are masked. Bilinear sampling gathers four neighboring RGB tokens for each valid height/view pair.

Let $\pi_v(q,h)$ denote the projected position of column $q$ at height $h$ in camera $v$. The interpolated RGB feature is
\begin{equation}
 f_{qhv}=\sum_{j\in\mathcal B(\pi_v(q,h))}
 w_{qhvj} f_j ,
\end{equation}
where $\mathcal B$ contains up to four valid neighbors and the interpolation weights sum to one. Candidate construction uses calibration, ego poses, and predefined heights, without sensor-depth or future-GT inputs.

\paragraph{Depth-guided RGB-to-LiDAR exchange.}
Within each bridge, a shared RGB depth head predicts a 32-bin distribution spanning 1--81\,m from RGB token features and a noise-level embedding. A triangular depth kernel converts this distribution into compatibility with each hypothesis depth. The log compatibility augments query--key attention scores.

Aggregation first selects among cameras at each height, then pools the resulting height-specific messages. The camera softmax includes a fixed zero-logit, zero-value null candidate. The height softmax includes a learned null score with zero message. These options allow a BEV query to avoid unsupported RGB evidence. Keeping height hypotheses separate until the second stage preserves vertical alternatives rather than prematurely averaging them.

\paragraph{Hierarchical attention normalization.}
For a BEV query $q$, height hypothesis $h$, and camera $v$, let $a_{qhv}$ combine the geometry-augmented query--key score with the log depth compatibility. Scores for invalid projections are masked. Within each attention head, the camera weights are
\begin{equation}
 \alpha_{qhv}=\frac{\exp(a_{qhv})}
 {1+\sum_{v'\in\mathcal V_{qh}}\exp(a_{qhv'})},
\end{equation}
where $\mathcal V_{qh}$ contains valid views. The constant one is the unnormalized mass of the zero-logit null camera. Weighted source values are aggregated per head and concatenated into a height-specific message $u_{qh}$. A small MLP then predicts a height score $\ell_{qh}$ from this message. With learned null-height logit $\eta$, the final pooling is
\begin{equation}
 \begin{aligned}
 \beta_{qh}&=\frac{\exp(\ell_{qh})}
 {\exp(\eta)+\sum_{h'}\exp(\ell_{qh'})},\\
 m_{R\rightarrow L,q}&=\sum_h\beta_{qh}u_{qh}.
 \end{aligned}
\end{equation}
Heights without a valid camera projection are suppressed. The two null choices let the network reject unsupported views or entire RGB messages. Depth compatibility is recomputed from noisy RGB features at each denoising update, while calibrated candidate locations remain fixed.

\paragraph{Reverse-indexed LiDAR-to-RGB exchange.}
The reverse path transposes the same calibrated projection relation. An RGB query receives the BEV columns whose projected bilinear support includes that image token. Repeated contributions from different heights or interpolation corners are merged into one RGB--BEV pair, retaining height-specific depths and support weights. When the candidate budget is exceeded, deterministic depth-stratified selection preserves near and far support, with geometric support and column identity resolving ordering. Each RGB query uses at most 64 unique BEV candidates.

The reverse path reuses the same RGB depth distribution. For RGB query $i$ and BEV candidate $q$, its compatibility prior is
\begin{equation}
 g_{iq}=\max_h\left[
 w_{iqh}\sum_b p_i(b)\,
 \kappa(d_b-d_{iqh})\right],
\end{equation}
where $p_i(b)$ is the predicted depth probability, $d_b$ a bin center, $d_{iqh}$ the candidate camera depth, and $\kappa$ the triangular kernel. The log prior augments content attention over unique columns. A zero-logit, zero-value null candidate is included, and the output bias is scaled by non-null attention mass so that an all-null query produces zero residual. Thus, both directions use sparse geometric candidates; the reverse path does not use dense global cross-attention or GT-based candidate selection.

\subsection{Geometry Supervision and Generation}
\paragraph{Observed depth, height, and visibility.}
Auxiliary labels are built from observed LiDAR returns projected with the sensor geometry. Depth cross-entropy supervises RGB depth distributions only where return evidence is valid and not excessively depth-ambiguous. Observed height counts supervise the forward height-selection distribution with KL divergence. Visibility is derived from the predicted depth distribution through its cumulative probabilities and supervised with binary cross-entropy on known cases. Unknown and ambiguous observations are masked rather than treated as empty space.

The two attention directions share the RGB depth predictor and the projection graph. Consequently, depth and visibility supervision shape the depth evidence used by both paths, while the height objective supervises the forward height-pooling head. Visibility is not an additional GT gate at inference.

\paragraph{Masked objectives across bridge depths.}
Each bridge has its own depth predictor, shared by its two attention directions. Auxiliary losses are averaged over all three bridges. With predictions indexed by $k$, the geometric objective is
\begin{equation}
 \begin{aligned}
 \mathcal L_{\mathrm{geom}}=\frac{1}{3}\sum_{k=1}^{3}\big[&
 \lambda_d\langle\mathrm{CE}(p^k,y_d)\rangle_{M_d}\\
 {}+&\lambda_h\langle\mathrm{KL}(y_h\Vert r^k)\rangle_{M_h}\\
 {}+&\lambda_v\langle\mathrm{BCE}(v^k,y_v)\rangle_{M_v}\big].
 \end{aligned}
\end{equation}
Masks $M_d$, $M_h$, and $M_v$ select known depth, height, and visibility labels, excluding the reference slot. Each masked average normalizes by its valid-label count and returns zero for an empty set. The supervised height distribution $r^k$ normalizes six physical-height logits; generative pooling additionally includes the learned null option. Visibility $v^k$ is derived from the depth distribution, so depth and visibility losses refine evidence shared by both attention directions. Height supervision updates the forward selection head. Future sensor labels enter these losses only, leaving inference candidate construction unchanged.

\paragraph{Local surface supervision.}
A predicted clean LiDAR latent is decoded through the frozen temporal VAE on spatial tiles. Observed hits and pre-hit free samples supervise voxel logits in the tile interior; boundary halos are excluded from scoring. Positive and negative logistic-margin terms encourage returns and suppress premature occupancy around the decoding threshold. The decoder parameters remain frozen, but gradients pass through it to the predicted latent. This links joint denoising to local surface geometry without requiring a trainable second decoder.

\paragraph{Adaptation and generation interfaces.}
Joint adaptation updates the bridges, geometry heads, RGB LoRA of rank 128, and LiDAR attention-projection LoRA of rank 32. Both VAEs, the inherited backbones, and inherited RGB CVA remain frozen. At each sampling update, the streams use the same noise level but independent noise realizations, exchange current-window messages at the three matched depths, and continue through their native blocks. RGB uses its reference-history path, while the first LiDAR latent is reclamped to the observed reference. Final latents are decoded into cropped six-view RGB and surface-ray LiDAR points. Future sensor observations supply auxiliary labels only during training.

The independent baselines use the same branch architectures and their own reference/layout pathways with all cross-modal messages bypassed. This isolates the role of geometric interaction from the native temporal and spatial operations of either branch.

%% file: tables/architecture_details.tex
\begin{table}[hbp]
\centering
\caption{Architectural interfaces for a 17-frame paired window. Shapes omit the batch axis. RGB shapes are per camera; there are six cameras. BEV token pitch is 2.56\,m after VAE compression and DiT patchification.}
\label{tab:supp_architecture}
\small
\setlength{\tabcolsep}{5pt}
\begin{tabular}{lll}
\toprule
Interface & RGB branch & LiDAR branch\\
\midrule
Sensor input & $3\times17\times432\times768$ per view & $96\times17\times640\times640$\\
VAE latent & $48\times5\times28\times48$ per view & $32\times5\times80\times80$\\
Tokens per latent slot & $14\times24$ per view & $40\times40$\\
DiT blocks / hidden width & $30\,/\,3072$ & $12\,/\,1280$\\
Layout input & Projected maps/boxes, RGB-VAE latents & 21-channel metric BEV layout\\
First-frame reference & Native RGB history path & Clamped first LiDAR latent\\
Bridge block indices & $10,20,30$ & $4,8,12$\\
Bridge width / attention heads & \multicolumn{2}{c}{$512\,/\,8$}\\
Joint branch adaptation & LoRA rank 128; inherited CVA frozen & Attention-projection LoRA rank 32\\
\bottomrule
\end{tabular}
\end{table}

%% file: tables/condition_channels.tex
\begin{table}[hbp]
\centering\small
\caption{Exact LiDAR layout channel order. Indices are zero-based. All masks share the same $640\times640$ metric BEV grid.}
\label{tab:supp_condition_channels}
\begin{tabular}{@{}lp{0.43\textwidth}p{0.38\textwidth}@{}}
\toprule
Indices & Channels & Encoding\\
\midrule
0--9 & Car, bus, truck, construction vehicle, emergency vehicle, other vehicle, pedestrian, two-wheeler, traffic cone, other obstacle & Ten independent box-footprint semantic masks\\
10--13 & Drivable area, road segment, road block, carpark area & Four map polygon masks; overlap is retained\\
14--15 & Box bottom and top & Stored meters; network input divided by eight\\
16--17 & Heading sine and cosine & Bounded orientation components\\
18--20 & Box geometry valid, map source valid, annotation time valid & Source validity, distinct from sensor occupancy\\
\bottomrule
\end{tabular}
\end{table}

%% file: sec/S_reconstruction.tex
\section{LiDAR VAE Reconstruction}
\label{sec:supp_vae_reconstruction}
We reconstruct GT 17-frame sequences on 149 nuScenes validation scenes with posterior modes, scoring only future frames. With a logit threshold of $-2$ and surface-ray decoding with ray-nearest fallback, our VAE achieves CD of 0.0889\,m and F1@0.2\,m of 93.14\%. Table~\ref{tab:supp_vae_reconstruction} reports quantitative comparisons. Figures~\ref{fig:vae_reconstruction_first} and~\ref{fig:vae_reconstruction_second} show preserved vehicle contours, road boundaries, and scan-line structure.

\input{tables/vae_reconstruction}

\FloatBarrier
\clearpage

\par\noindent\begin{minipage}{\textwidth}
\centering
\includegraphics[width=\textwidth,height=0.425\textheight,keepaspectratio]{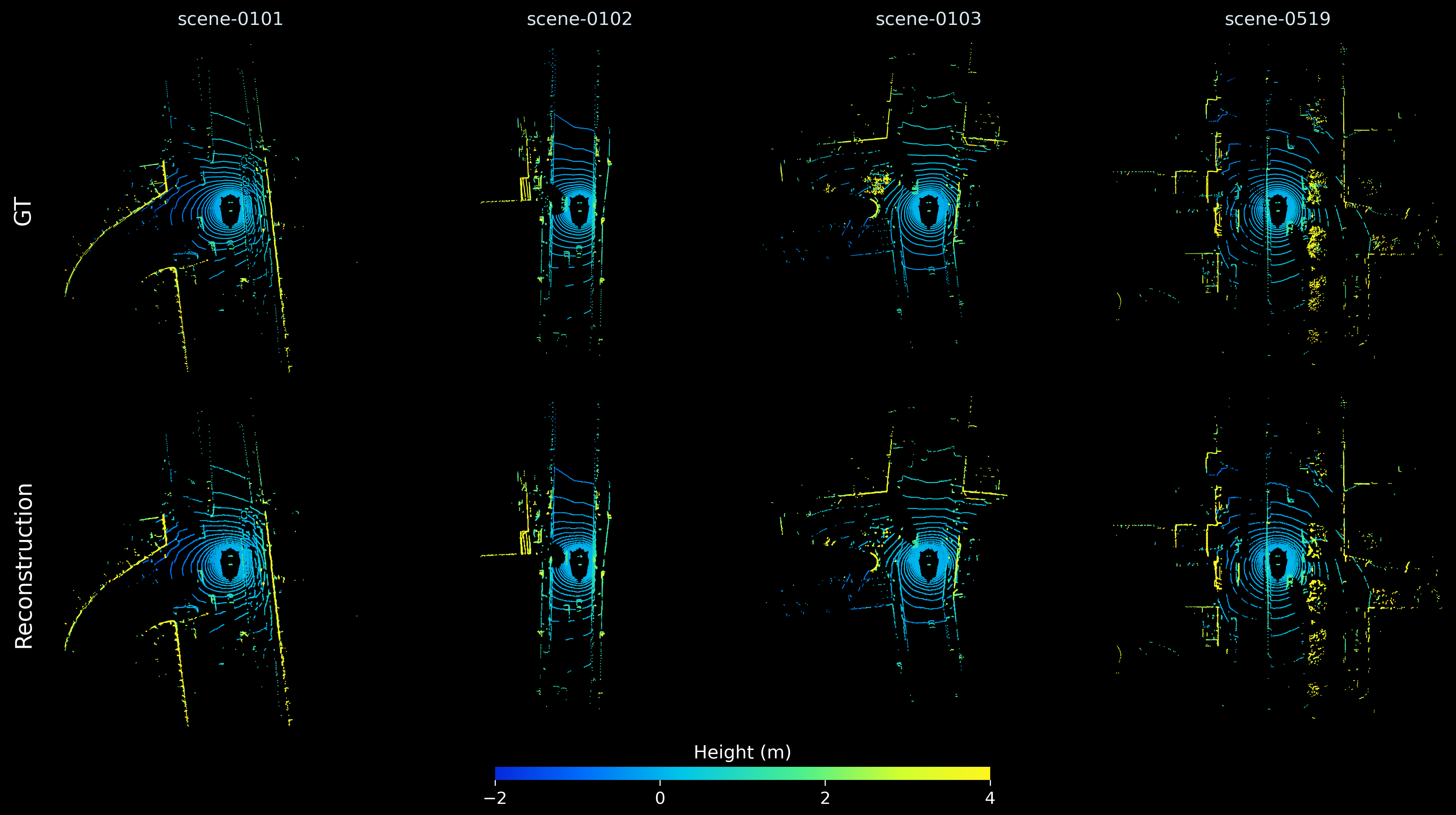}
\captionof{figure}{LiDAR VAE reconstruction on nuScenes scenes 0101, 0102, 0103, and 0519. GT is above reconstruction. Panels share a $102.4\times102.4$\,m BEV field, point size, and height palette, without height filtering or point subsampling.}
\label{fig:vae_reconstruction_first}
\end{minipage}\par

\medskip
\par\noindent\begin{minipage}{\textwidth}
\centering
\includegraphics[width=\textwidth,height=0.425\textheight,keepaspectratio]{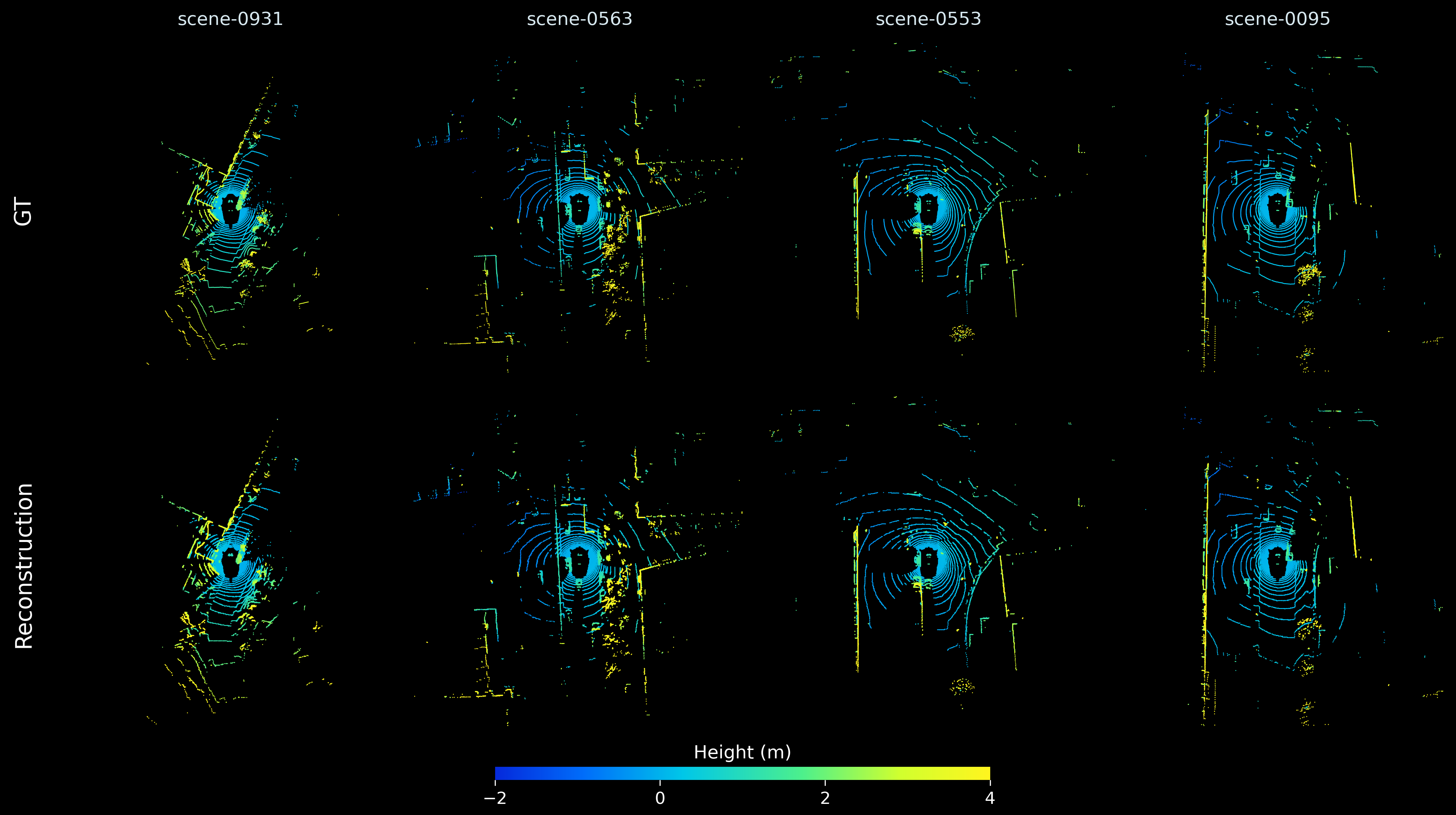}
\captionof{figure}{Additional LiDAR VAE reconstructions on nuScenes scenes 0931, 0563, 0553, and 0095. GT is above reconstruction. Visualization settings match Fig.~\ref{fig:vae_reconstruction_first}.}
\label{fig:vae_reconstruction_second}
\end{minipage}\par

%% file: tables/vae_reconstruction.tex
\begin{table}[htbp]
\centering
\caption{LiDAR reconstruction on nuScenes. Prior scores: UniDriveDreamer Table 2; protocols unspecified. Ours: CD (m) and F1@0.2\,m. F1 uses a $[0,1]$ scale.}
\label{tab:supp_vae_reconstruction}
\small
\setlength{\tabcolsep}{7pt}
\begin{tabular}{lrr}
\toprule
Method & CD$\downarrow$ & F1$\uparrow$\\
\midrule
OmniGen & 0.793 & 0.742\\
UniDriveDreamer & 0.154 & 0.900\\
\midrule
Ours & $\mathbf{0.0889}$ & $\mathbf{0.9314}$\\
\bottomrule
\end{tabular}
\end{table}

%% file: sec/S_nuscenes_joint.tex
\section{Additional nuScenes Joint-generation Results}
\label{sec:supp_nuscenes_joint}
\subsection{RGB--LiDAR Correspondence}
Figure~\ref{fig:supp_nuscenes_consistency} shows paired predictions on two nuScenes validation scenes. We project generated LiDAR returns from selected vehicle-layout boxes onto the corresponding generated camera views. Matching colors and enlarged crops connect each vehicle's image appearance with its BEV geometry. Both modalities come from the same joint sampling run.

\par\noindent\begin{minipage}{\textwidth}
\centering
\includegraphics[width=\textwidth,height=0.72\textheight,keepaspectratio]{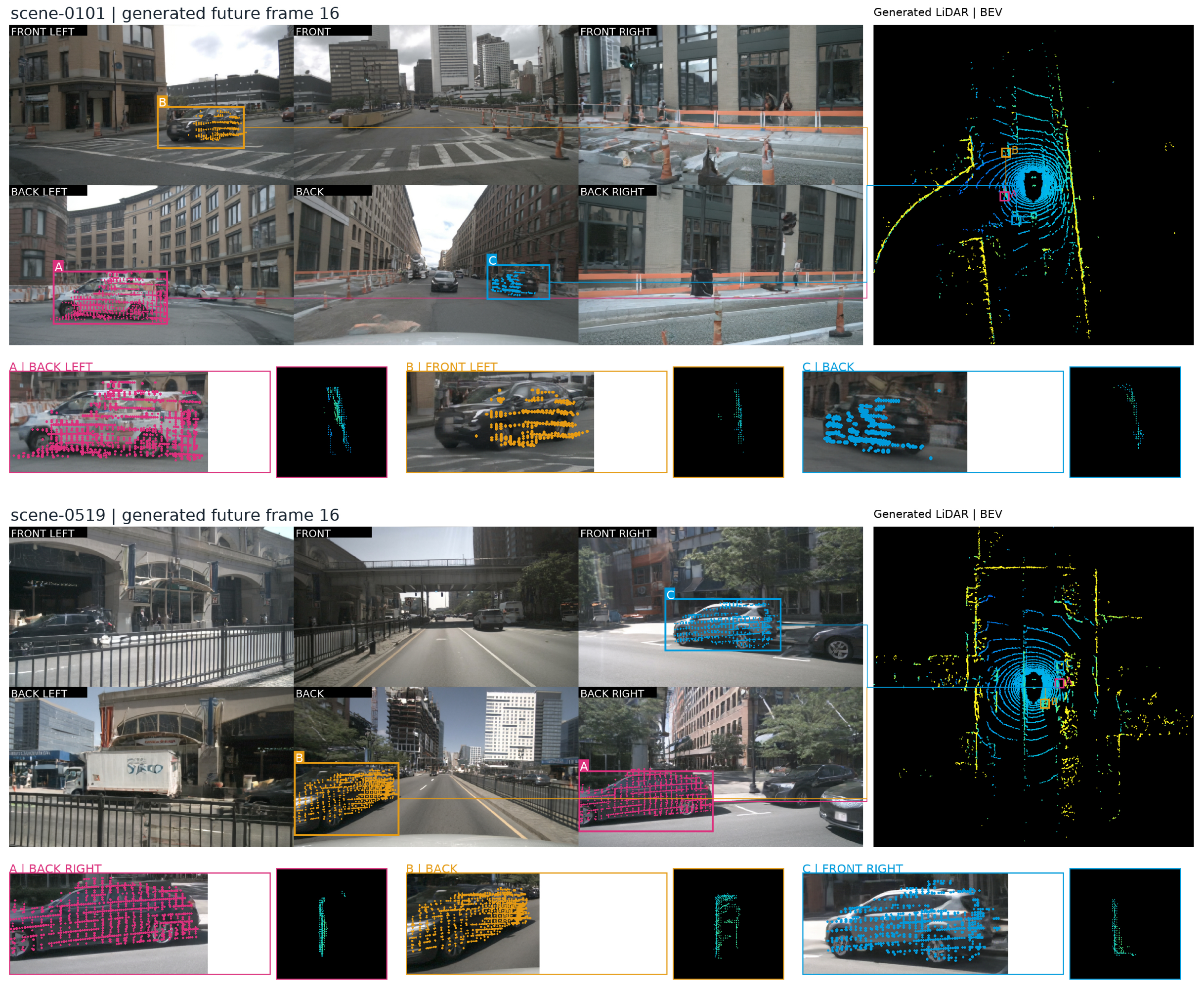}
\captionof{figure}{Joint RGB--LiDAR correspondence on scenes 0101 and 0519. Each example shows six generated camera views, a generated LiDAR BEV, and three matched vehicle details. Projected points and target boxes use matching colors; BEV point colors encode height in $[-2,4]$\,m. All displayed sensor outputs are generated at future frame 16 of a single window.}
\label{fig:supp_nuscenes_consistency}
\end{minipage}\par

\subsection{Autoregressive Joint Generation}
Figures~\ref{fig:supp_nuscenes_ar0926} and~\ref{fig:supp_nuscenes_ar0782} show 64 future pairs across four windows. Known layouts are supplied throughout. Only the initial sensor pair is observed; later windows re-encode generated RGB endpoints and LiDAR occupancy as references. Snapshots at future frames 16, 32, 48, and 64 cover the endpoints of all four generated windows.

\clearpage
\par\noindent\begin{minipage}{\textwidth}
\centering
\includegraphics[width=\textwidth,height=0.78\textheight,keepaspectratio]{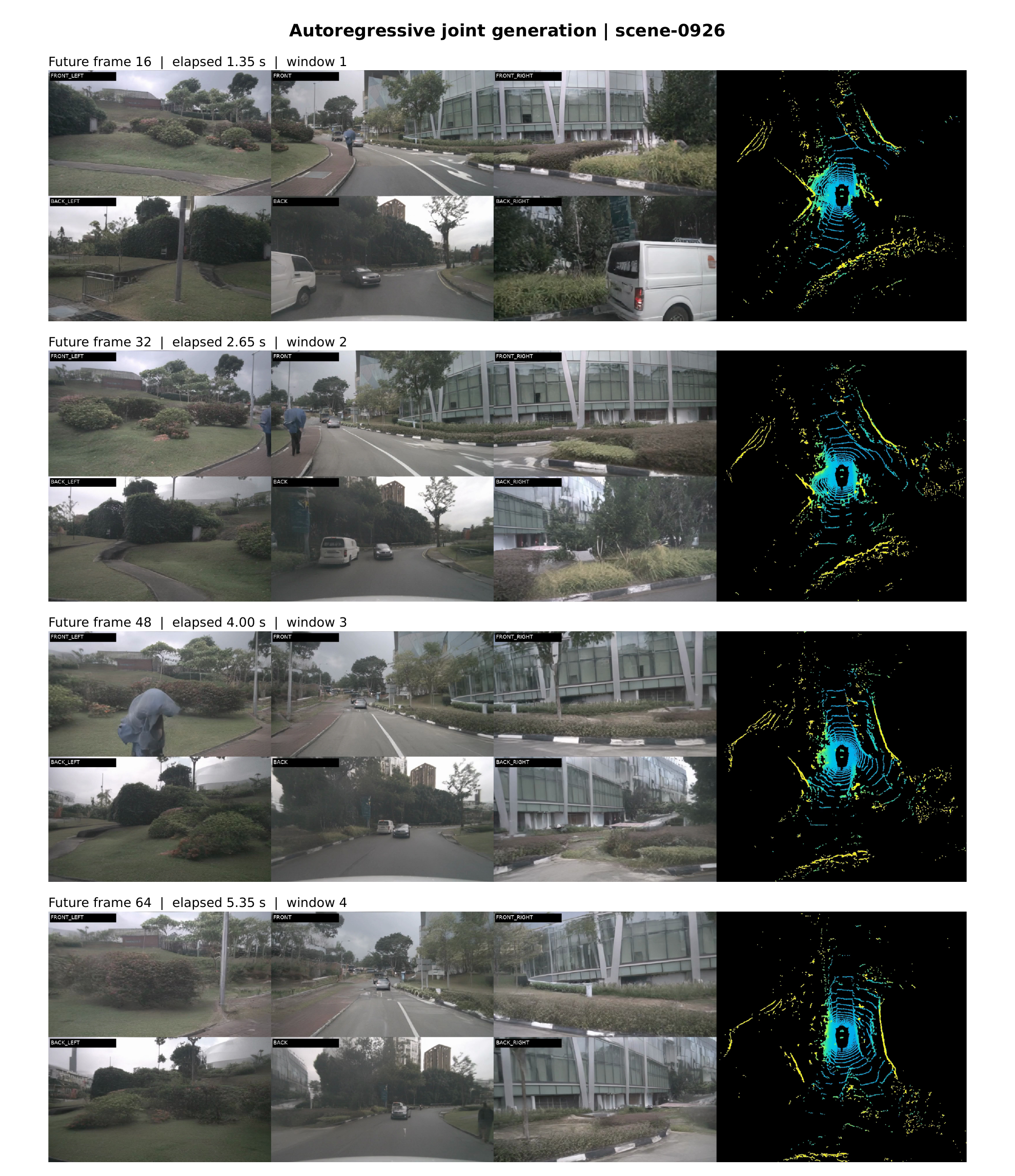}
\captionof{figure}{Autoregressive joint generation on scene-0926. Each row contains six generated RGB views and the concurrent generated LiDAR BEV. The curved road, nearby vehicles, and changing viewpoints are shown across four windows. Elapsed times follow the native timestamps. GT and condition panels are omitted.}
\label{fig:supp_nuscenes_ar0926}
\end{minipage}\par

\clearpage
\par\noindent\begin{minipage}{\textwidth}
\centering
\includegraphics[width=\textwidth,height=0.78\textheight,keepaspectratio]{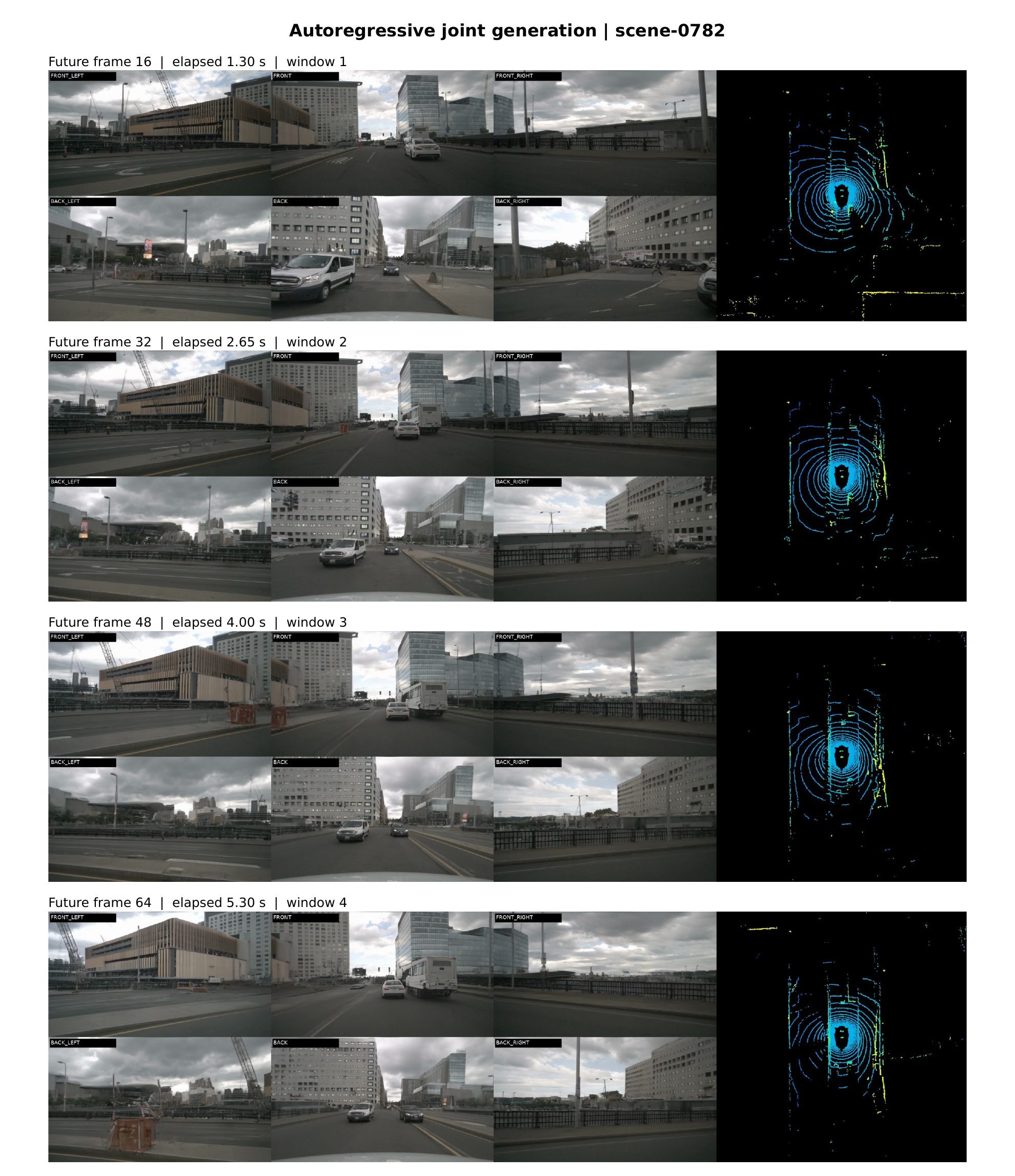}
\captionof{figure}{Autoregressive joint generation on scene-0782 with the same layout and display settings. Six-view RGB and LiDAR BEV observations follow the evolving urban scene through future frame 64. Point colors encode height in $[-2,4]$\,m; elapsed times are measured from the initial reference. Only generated results are displayed.}
\label{fig:supp_nuscenes_ar0782}
\end{minipage}\par

%% file: sec/S_waymo.tex
\section{Additional Waymo LiDAR Results}
\label{sec:waymo_supplement}
We use separately adapted Waymo LiDAR models with a framewise VAE, voxel-center decoding, and TOP-LiDAR first returns: the 135k checkpoint for camera alignment and the 70k checkpoint for autoregressive generation.

\subsection{RGB--LiDAR Correspondence}
Figure~\ref{fig:waymo_alignment} shows three held-out frames with generated LiDAR projected onto recorded RGB. Projection retains native calibration and iterative ego-motion/rolling-shutter correction under a static-world approximation; independent object motion is uncorrected.

\par\noindent\begin{minipage}{\textwidth}
\centering
\includegraphics[width=\textwidth,height=0.76\textheight,keepaspectratio]{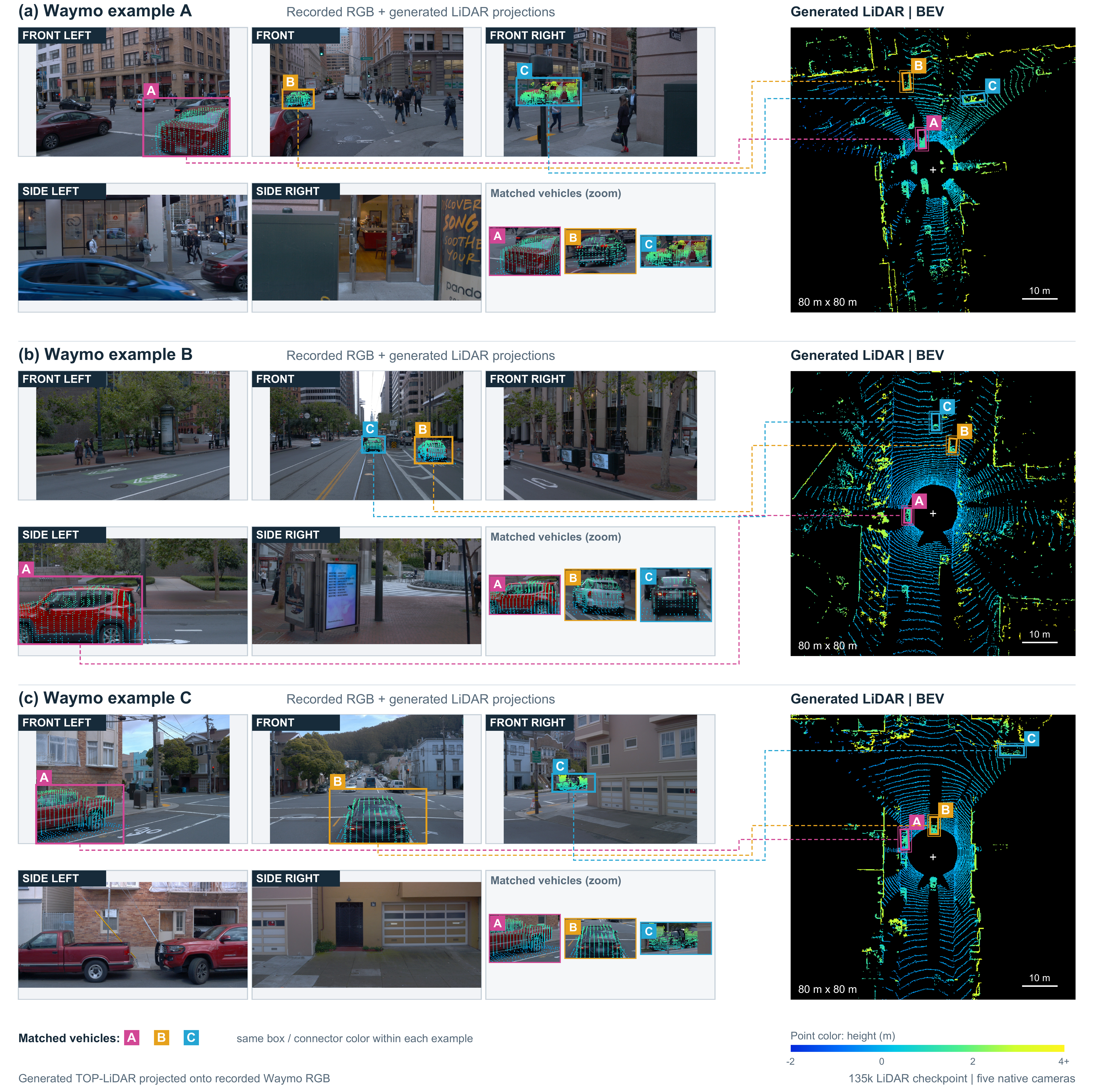}
\captionof{figure}{Waymo RGB--LiDAR correspondence with the 135k checkpoint. Five recorded camera views, matched vehicle crops, and an $80\!\times\!80$\,m BEV crop are shown per example. Colors link the same annotated vehicles; points are colored by height. All three examples use generated future frames at window position 16.}
\label{fig:waymo_alignment}
\end{minipage}\par

\clearpage
\subsection{Long Autoregressive LiDAR Sequences}
Figure~\ref{fig:waymo_AR} compares three sequences from five 17-frame windows with shared boundaries: 80 generated future sweeps over approximately eight seconds. Only the first window reads a GT reference latent; each subsequent window uses the previous generated final latent, with supplied layouts throughout. Sequences A, B, and C have net ego displacements of 0.3, 24.1, and 37.2\,m, respectively.

\par\noindent\begin{minipage}{\textwidth}
\centering
\includegraphics[width=\textwidth,height=0.78\textheight,keepaspectratio]{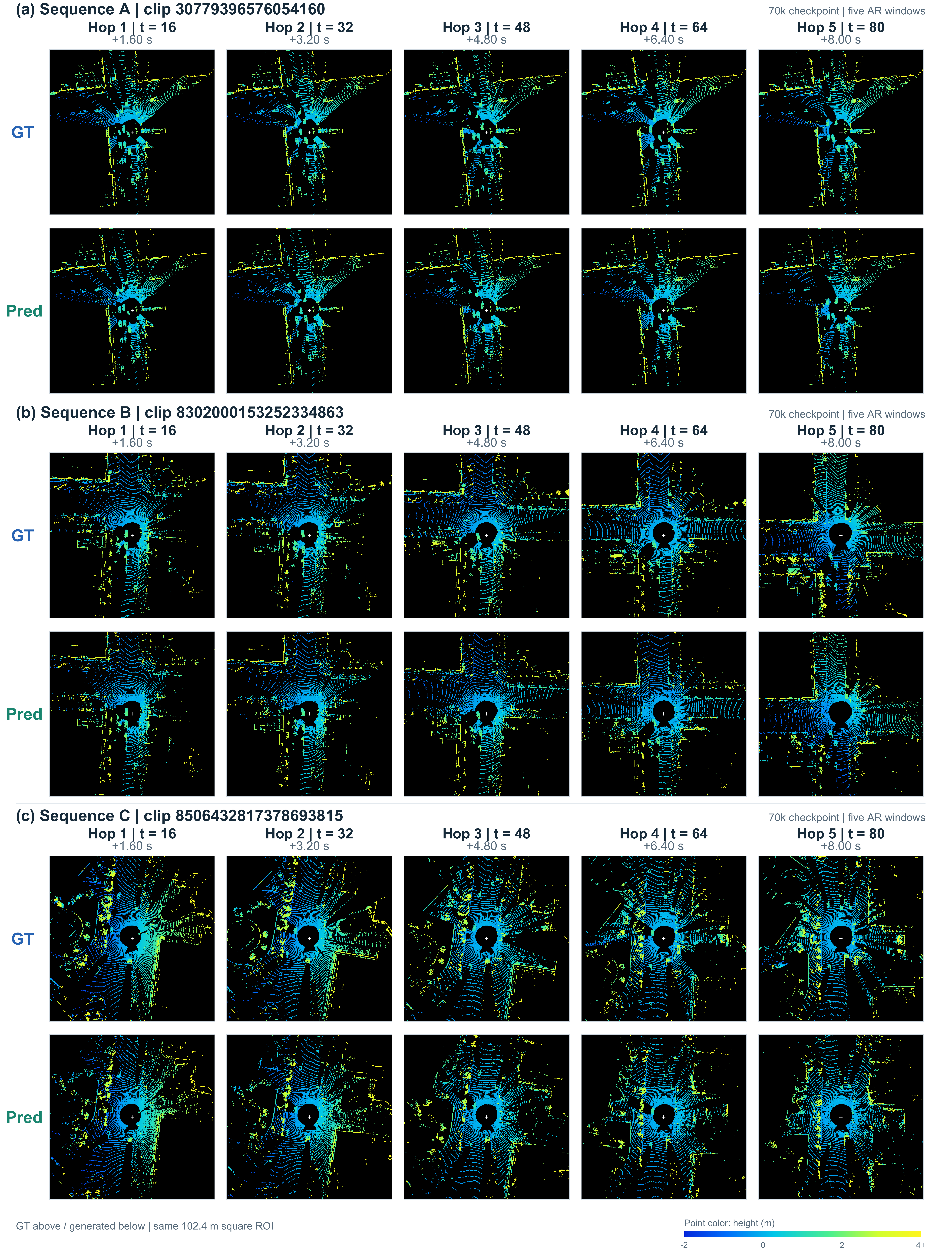}
\captionof{figure}{Five-window autoregressive Waymo LiDAR generation with the 70k checkpoint. GT is above prediction in each sequence. Columns show future offsets 16, 32, 48, 64, and 80 (approximately 1.6--8.0\,s). All panels share an ego-centric $102.4\!\times\!102.4$\,m ROI, scale, point marker, and height palette, without point subsampling.}
\label{fig:waymo_AR}
\end{minipage}\par

%% file: main.bbl
\begin{thebibliography}{59}
\providecommand{\natexlab}[1]{#1}
\providecommand{\url}[1]{\texttt{#1}}
\expandafter\ifx\csname urlstyle\endcsname\relax
  \providecommand{\doi}[1]{doi: #1}\else
  \providecommand{\doi}{doi: \begingroup \urlstyle{rm}\Url}\fi

\bibitem[Caccia et~al.(2019)Caccia, van Hoof, Courville, and Pineau]{lidarvae}
Lucas Caccia, Herke van Hoof, Aaron Courville, and Joelle Pineau.
\newblock {Deep Generative Modeling of LiDAR Data}.
\newblock In \emph{Proceedings of the IEEE/RSJ International Conference on
  Intelligent Robots and Systems (IROS)}, pages 5034--5040, 2019.

\bibitem[Caesar et~al.(2020)Caesar, Bankiti, Lang, Vora, Liong, Xu, Krishnan,
  Pan, Baldan, and Beijbom]{nuscenes}
Holger Caesar, Varun Bankiti, Alex~H. Lang, Sourabh Vora, Venice~Erin Liong,
  Qiang Xu, Anush Krishnan, Yu Pan, Giancarlo Baldan, and Oscar Beijbom.
\newblock {nuScenes: A Multimodal Dataset for Autonomous Driving}.
\newblock In \emph{Proceedings of the IEEE/CVF Conference on Computer Vision
  and Pattern Recognition (CVPR)}, pages 11621--11631, 2020.

\bibitem[Cai et~al.(2026)Cai, Liu, Zhou, Hu, Xiang, Zhang, Zhang, Zhan, Zhan,
  and Lang]{drivelidar4d}
Kaiwen Cai, Xinze Liu, Xia Zhou, Hengtong Hu, Jie Xiang, Luyao Zhang, Xueyang
  Zhang, Kun Zhan, Yifei Zhan, and Xianpeng Lang.
\newblock {DriveLiDAR4D: Sequential and Controllable LiDAR Scene Generation for
  Autonomous Driving}.
\newblock In \emph{Proceedings of the AAAI Conference on Artificial
  Intelligence}, pages 2525--2533, 2026.

\bibitem[Chen et~al.(2025)Chen, Wu, Liu, Guo, Ni, Xia, and Xia]{unimlvg}
Rui Chen, Zehuan Wu, Yichen Liu, Yuxin Guo, Jingcheng Ni, Haifeng Xia, and Siyu
  Xia.
\newblock {UniMLVG: Unified Framework for Multi-view Long Video Generation with
  Comprehensive Control Capabilities for Autonomous Driving}.
\newblock In \emph{Proceedings of the IEEE/CVF International Conference on
  Computer Vision (ICCV)}, pages 25453--25463, 2025.

\bibitem[Gao et~al.(2024{\natexlab{a}})Gao, Chen, Xie, Hong, Li, Yeung, and
  Xu]{magicdrive}
Ruiyuan Gao, Kai Chen, Enze Xie, Lanqing Hong, Zhenguo Li, Dit-Yan Yeung, and
  Qiang Xu.
\newblock {MagicDrive: Street View Generation with Diverse 3D Geometry
  Control}.
\newblock In \emph{Proceedings of the International Conference on Learning
  Representations (ICLR)}, 2024{\natexlab{a}}.

\bibitem[Gao et~al.(2025)Gao, Chen, Xiao, Hong, Li, and Xu]{magicdrivev2}
Ruiyuan Gao, Kai Chen, Bo Xiao, Lanqing Hong, Zhenguo Li, and Qiang Xu.
\newblock {MagicDrive-V2: High-Resolution Long Video Generation for Autonomous
  Driving with Adaptive Control}.
\newblock In \emph{Proceedings of the IEEE/CVF International Conference on
  Computer Vision (ICCV)}, pages 28135--28144, 2025.

\bibitem[Gao et~al.(2024{\natexlab{b}})Gao, Yang, Chen, Chitta, Qiu, Geiger,
  Zhang, and Li]{vista}
Shenyuan Gao, Jiazhi Yang, Li Chen, Kashyap Chitta, Yihang Qiu, Andreas Geiger,
  Jun Zhang, and Hongyang Li.
\newblock {Vista: A Generalizable Driving World Model with High Fidelity and
  Versatile Controllability}.
\newblock In \emph{Advances in Neural Information Processing Systems}, pages
  91560--91596, 2024{\natexlab{b}}.

\bibitem[Guo et~al.(2025)Guo, Wu, Xiong, Xu, Zhou, Xu, Xu, Sun, Wang, Chen, Ye,
  Liu, and Wang]{genesis}
Xiangyu Guo, Zhanqian Wu, Kaixin Xiong, Ziyang Xu, Lijun Zhou, Gangwei Xu,
  Shaoqing Xu, Haiyang Sun, Bing Wang, Guang Chen, Hangjun Ye, Wenyu Liu, and
  Xinggang Wang.
\newblock {Genesis: Multimodal Driving Scene Generation with Spatio-Temporal
  and Cross-Modal Consistency}.
\newblock In \emph{Advances in Neural Information Processing Systems}, pages
  60431--60455, 2025.

\bibitem[Heusel et~al.(2017)Heusel, Ramsauer, Unterthiner, Nessler, and
  Hochreiter]{fid}
Martin Heusel, Hubert Ramsauer, Thomas Unterthiner, Bernhard Nessler, and Sepp
  Hochreiter.
\newblock {GANs Trained by a Two Time-Scale Update Rule Converge to a Local
  Nash Equilibrium}.
\newblock In \emph{Advances in Neural Information Processing Systems}, 2017.

\bibitem[Ho et~al.(2020)Ho, Jain, and Abbeel]{ddpm}
Jonathan Ho, Ajay Jain, and Pieter Abbeel.
\newblock {Denoising Diffusion Probabilistic Models}.
\newblock In \emph{Advances in Neural Information Processing Systems}, pages
  6840--6851, 2020.

\bibitem[Ho et~al.(2022)Ho, Salimans, Gritsenko, Chan, Norouzi, and
  Fleet]{videodiffusion}
Jonathan Ho, Tim Salimans, Alexey Gritsenko, William Chan, Mohammad Norouzi,
  and David~J. Fleet.
\newblock {Video Diffusion Models}.
\newblock In \emph{Advances in Neural Information Processing Systems}, pages
  8633--8646, 2022.

\bibitem[Hu et~al.(2022)Hu, Shen, Wallis, Allen-Zhu, Li, Wang, Wang, and
  Chen]{lora}
Edward~J. Hu, Yelong Shen, Phillip Wallis, Zeyuan Allen-Zhu, Yuanzhi Li, Shean
  Wang, Lu Wang, and Weizhu Chen.
\newblock {LoRA: Low-Rank Adaptation of Large Language Models}.
\newblock In \emph{Proceedings of the International Conference on Learning
  Representations (ICLR)}, 2022.

\bibitem[Hu et~al.(2026)Hu, Zhou, Fu, Li, Wang, Wang, Liao, Xie, and
  Sun]{autoawg}
Jiagao Hu, Daiguo Zhou, Danzhen Fu, Fuhao Li, Zepeng Wang, Fei Wang, Wenhua
  Liao, Jiayi Xie, and Haiyang Sun.
\newblock {AutoAWG: Adverse Weather Generation with Adaptive Multi-Controls for
  Automotive Videos}.
\newblock In \emph{Proceedings of the ACM International Conference on
  Multimedia Retrieval (ICMR)}, pages 835--844, 2026.

\bibitem[Hu et~al.(2024)Hu, Zhang, and Hu]{rangeldm}
Qianjiang Hu, Zhimin Zhang, and Wei Hu.
\newblock {RangeLDM: Fast Realistic LiDAR Point Cloud Generation}.
\newblock In \emph{Proceedings of the European Conference on Computer Vision
  (ECCV)}, pages 115--135, 2024.

\bibitem[Kingma and Welling(2014)]{vae}
Diederik~P. Kingma and Max Welling.
\newblock {Auto-Encoding Variational Bayes}.
\newblock In \emph{Proceedings of the International Conference on Learning
  Representations (ICLR)}, 2014.

\bibitem[Kou(2026)]{kou2026videolidar}
Yuehan Kou.
\newblock {Generative Video-LiDAR World Models for Long-Horizon Multimodal
  Scene Simulation with Temporal and Geometric Consistency}.
\newblock \emph{Discover Computing}, 29:\penalty0 782, 2026.

\bibitem[Lei et~al.(2026)Lei, Huang, Yao, Xie, Wang, Wang, Lv, Xu, Ye, Liu,
  Cheng, Zhang, Ma, and Liu]{drivecascade}
Shuangming Lei, Yuehao Huang, Yi Yao, Yijia Xie, Jingke Wang, Ruoyu Wang,
  Jiajun Lv, Guanglin Xu, Aixue Ye, Bingbing Liu, Siyuan Cheng, Hongbo Zhang,
  Yukai Ma, and Yong Liu.
\newblock {Drive-Cascade: Autoregressive Occupancy to LiDAR and Video
  Synthesis}.
\newblock Project manuscript, 2026.

\bibitem[Li et~al.(2025)Li, Guo, Liu, Zou, Ding, Chen, Zhu, Tan, Zhang, Wang,
  Zhou, Zhang, Qi, Zhao, Yang, Zeng, and Jin]{uniscene}
Bohan Li, Jiazhe Guo, Hongsi Liu, Yingshuang Zou, Yikang Ding, Xiwu Chen, Hu
  Zhu, Feiyang Tan, Chi Zhang, Tiancai Wang, Shuchang Zhou, Li Zhang, Xiaojuan
  Qi, Hao Zhao, Mu Yang, Wenjun Zeng, and Xin Jin.
\newblock {UniScene: Unified Occupancy-centric Driving Scene Generation}.
\newblock In \emph{Proceedings of the IEEE/CVF Conference on Computer Vision
  and Pattern Recognition (CVPR)}, pages 11971--11981, 2025.

\bibitem[Li et~al.(2024)Li, Zhang, and Ye]{drivingdiffusion}
Xiaofan Li, Yifu Zhang, and Xiaoqing Ye.
\newblock {DrivingDiffusion: Layout-Guided Multi-View Driving Scenarios Video
  Generation with Latent Diffusion Model}.
\newblock In \emph{Proceedings of the European Conference on Computer Vision
  (ECCV)}, pages 469--485, 2024.

\bibitem[Liang et~al.(2026)Liang, Liu, Yang, Lu, Li, Kong, Zhao, and
  Ooi]{lidarcrafter}
Alan Liang, Youquan Liu, Yu Yang, Dongyue Lu, Linfeng Li, Lingdong Kong, Huaici
  Zhao, and Wei~Tsang Ooi.
\newblock {LiDARCrafter: Dynamic 4D World Modeling from LiDAR Sequences}.
\newblock In \emph{Proceedings of the AAAI Conference on Artificial
  Intelligence}, pages 18406--18414, 2026.

\bibitem[Liang et~al.(2020)Liang, Zhang, Zhang, Zhao, and Pu]{rangercnn}
Zhidong Liang, Ming Zhang, Zehan Zhang, Xian Zhao, and Shiliang Pu.
\newblock {RangeRCNN: Towards Fast and Accurate 3D Object Detection with Range
  Image Representation}.
\newblock \emph{arXiv preprint arXiv:2009.00206}, 2020.

\bibitem[Lin et~al.(2026)Lin, Shi, Huang, Zhuang, Zhang, Liu, Qu, and
  Zhao]{riskmv}
Hongyi Lin, Wenxiu Shi, Heye Huang, Dingyi Zhuang, Song Zhang, Yang Liu, Xiaobo
  Qu, and Jinhua Zhao.
\newblock {Risk-Controllable Multi-View Diffusion for Driving Scenario
  Generation}.
\newblock In \emph{Proceedings of the IEEE/CVF Conference on Computer Vision
  and Pattern Recognition Workshops (CVPRW)}, pages 5169--5178, 2026.

\bibitem[Lipman et~al.(2023)Lipman, Chen, Ben-Hamu, Nickel, and
  Le]{flowmatching}
Yaron Lipman, Ricky T.~Q. Chen, Heli Ben-Hamu, Maximilian Nickel, and Matt Le.
\newblock {Flow Matching for Generative Modeling}.
\newblock In \emph{Proceedings of the International Conference on Learning
  Representations (ICLR)}, 2023.

\bibitem[Liu et~al.(2023)Liu, Tang, Amini, Yang, Mao, Rus, and Han]{bevfusion}
Zhijian Liu, Haotian Tang, Alexander Amini, Xinyu Yang, Huizi Mao, Daniela~L.
  Rus, and Song Han.
\newblock {BEVFusion: Multi-Task Multi-Sensor Fusion with Unified Bird's-Eye
  View Representation}.
\newblock In \emph{Proceedings of the IEEE International Conference on Robotics
  and Automation (ICRA)}, pages 2774--2781, 2023.

\bibitem[Nakashima and Kurazume(2024)]{r2dm}
Kazuto Nakashima and Ryo Kurazume.
\newblock {LiDAR Data Synthesis with Denoising Diffusion Probabilistic Models}.
\newblock In \emph{Proceedings of the IEEE International Conference on Robotics
  and Automation (ICRA)}, pages 14724--14731, 2024.

\bibitem[Ni et~al.(2026)Ni, Zhao, Wang, Zhu, Qin, Chen, Jia, Huang, and
  Mei]{recondreamerrl}
Chaojun Ni, Guosheng Zhao, Xiaofeng Wang, Zheng Zhu, Wenkang Qin, Xinze Chen,
  Guanghong Jia, Guan Huang, and Wenjun Mei.
\newblock {ReconDreamer-RL: Enhancing Reinforcement Learning via
  Diffusion-Based Reconstruction}.
\newblock In \emph{Proceedings of the European Conference on Computer Vision
  (ECCV)}, pages 677--696, 2026.

\bibitem[Ni et~al.(2025)Ni, Guo, Liu, Chen, Lu, and Wu]{maskgwm}
Jingcheng Ni, Yuxin Guo, Yichen Liu, Rui Chen, Lewei Lu, and Zehuan Wu.
\newblock {MaskGWM: A Generalizable Driving World Model with Video Mask
  Reconstruction}.
\newblock In \emph{Proceedings of the IEEE/CVF Conference on Computer Vision
  and Pattern Recognition (CVPR)}, pages 22381--22391, 2025.

\bibitem[{OpenDWM Contributors}(2025)]{opendwm}
{OpenDWM Contributors}.
\newblock {OpenDWM: Open Driving World Models}.
\newblock \url{https://github.com/SenseTime-FVG/OpenDWM}, 2025.
\newblock Software repository.

\bibitem[Peebles and Xie(2023)]{dit}
William Peebles and Saining Xie.
\newblock {Scalable Diffusion Models with Transformers}.
\newblock In \emph{Proceedings of the IEEE/CVF International Conference on
  Computer Vision (ICCV)}, pages 4195--4205, 2023.

\bibitem[Qiao et~al.(2026)Qiao, Wang, Chen, Huang, Li, Chou, Wang, and
  Shen]{merope}
Zhijian Qiao, Xinjiang Wang, Jiajie Chen, Haoming Huang, Meng Li, Chih-Chung
  Chou, Jing Wang, and Shaojie Shen.
\newblock {MeRoPE: Metric Rotary Position Embedding for Camera-Controlled Video
  Generation}.
\newblock \emph{arXiv preprint arXiv:2609.01252}, 2026.

\bibitem[Qu et~al.(2026)Qu, Zhang, Wang, Mei, Liu, Huang, Lee, and Xiao]{t2ldm}
Wentao Qu, Qi Zhang, Chenxu Wang, Guofeng Mei, Yongfei Liu, Xiaoshui Huang,
  Gim~Hee Lee, and Liang Xiao.
\newblock {T2LDM++: A Self-Conditioned Representation Guided Diffusion Model
  for Realistic Text-to-LiDAR Scene Generation}.
\newblock \emph{arXiv preprint arXiv:2606.30147}, 2026.

\bibitem[Ran et~al.(2024)Ran, Guizilini, and Wang]{lidm}
Haoxi Ran, Vitor Guizilini, and Yue Wang.
\newblock {Towards Realistic Scene Generation with LiDAR Diffusion Models}.
\newblock In \emph{Proceedings of the IEEE/CVF Conference on Computer Vision
  and Pattern Recognition (CVPR)}, pages 14738--14748, 2024.

\bibitem[Ren et~al.(2025)Ren, Lu, Cao, Gao, Huang, Sabour, Shen, Pfaff, Wu,
  Chen, Kim, Gao, Leal-Taixe, Chen, Fidler, and Ling]{cosmosdrive}
Xuanchi Ren, Yifan Lu, Tianshi Cao, Ruiyuan Gao, Shengyu Huang, Amirmojtaba
  Sabour, Tianchang Shen, Tobias Pfaff, Jay~Zhangjie Wu, Runjian Chen,
  Seung~Wook Kim, Jun Gao, Laura Leal-Taixe, Mike Chen, Sanja Fidler, and Huan
  Ling.
\newblock {Cosmos-Drive-Dreams: Scalable Synthetic Driving Data Generation with
  World Foundation Models}.
\newblock \emph{arXiv preprint arXiv:2506.09042}, 2025.

\bibitem[Rombach et~al.(2022)Rombach, Blattmann, Lorenz, Esser, and Ommer]{ldm}
Robin Rombach, Andreas Blattmann, Dominik Lorenz, Patrick Esser, and Bj{\"o}rn
  Ommer.
\newblock {High-Resolution Image Synthesis with Latent Diffusion Models}.
\newblock In \emph{Proceedings of the IEEE/CVF Conference on Computer Vision
  and Pattern Recognition (CVPR)}, pages 10684--10695, 2022.

\bibitem[Su et~al.(2024)Su, Ahmed, Lu, Pan, Bo, and Liu]{roformer}
Jianlin Su, Murtadha Ahmed, Yu Lu, Shengfeng Pan, Wen Bo, and Yunfeng Liu.
\newblock {RoFormer: Enhanced Transformer with Rotary Position Embedding}.
\newblock \emph{Neurocomputing}, 568:\penalty0 127063, 2024.

\bibitem[Sun et~al.(2020)Sun, Kretzschmar, Dotiwalla, Chouard, Patnaik, Tsui,
  Guo, Zhou, Chai, Caine, Vasudevan, Han, Ngiam, Zhao, Timofeev, Ettinger,
  Krivokon, Gao, Joshi, Zhang, Shlens, Chen, and Anguelov]{waymo}
Pei Sun, Henrik Kretzschmar, Xerxes Dotiwalla, Aurelien Chouard, Vijaysai
  Patnaik, Paul Tsui, James Guo, Yin Zhou, Yuning Chai, Benjamin Caine, Vijay
  Vasudevan, Wei Han, Jiquan Ngiam, Hang Zhao, Aleksei Timofeev, Scott
  Ettinger, Maxim Krivokon, Amy Gao, Aditya Joshi, Yu Zhang, Jonathon Shlens,
  Zhifeng Chen, and Dragomir Anguelov.
\newblock {Scalability in Perception for Autonomous Driving: Waymo Open
  Dataset}.
\newblock In \emph{Proceedings of the IEEE/CVF Conference on Computer Vision
  and Pattern Recognition (CVPR)}, pages 2446--2454, 2020.

\bibitem[Tang et~al.(2025)Tang, Ma, Zhou, Wang, Yan, Zhang, Zhan, Jia, Lang,
  Bian, Yu, and Liang]{omnigen}
Tao Tang, Enhui Ma, Xia Zhou, Letian Wang, Tianyi Yan, Xueyang Zhang, Kun Zhan,
  Peng Jia, Xianpeng Lang, Jia-Wang Bian, Kaicheng Yu, and Xiaodan Liang.
\newblock {OmniGen: Unified Multimodal Sensor Generation for Autonomous
  Driving}.
\newblock In \emph{Proceedings of the ACM International Conference on
  Multimedia (ACM MM)}, pages 9365--9374, 2025.

\bibitem[Unterthiner et~al.(2018)Unterthiner, van Steenkiste, Kurach, Marinier,
  Michalski, and Gelly]{fvd}
Thomas Unterthiner, Sjoerd van Steenkiste, Karol Kurach, Raphael Marinier,
  Marcin Michalski, and Sylvain Gelly.
\newblock {Towards Accurate Generative Models of Video: A New Metric \&
  Challenges}.
\newblock \emph{arXiv preprint arXiv:1812.01717}, 2018.

\bibitem[{Wan Team}(2025)]{wan}
{Wan Team}.
\newblock {Wan: Open and Advanced Large-Scale Video Generative Models}.
\newblock \emph{arXiv preprint arXiv:2503.20314}, 2025.

\bibitem[Wang et~al.(2026{\natexlab{a}})Wang, Zhang, Guan, Zhou, Cui, Wang,
  Zhu, Zheng, Chen, Yang, Deng, Tan, Zhou, Dai, Shen, Chen, Wang, and
  Zhu]{behaviorworldgen}
Jiaqi Wang, Zhuo Zhang, Haining Guan, Tingguang Zhou, Haowen Cui, Chuanye Wang,
  Zhongyang Zhu, Yulong Zheng, Xuefeng Chen, Zhen Yang, Tianchen Deng, Feiyang
  Tan, Hangning Zhou, Bo Dai, Lixia Shen, Xiwu Chen, Xiyang Wang, and Jiajun
  Zhu.
\newblock {BehaviorWorldGen: Closing the Loop between Action Models and World
  Simulators via Controllable Behavior-Aware Structured World Generation}.
\newblock \emph{arXiv preprint arXiv:2608.22187}, 2026{\natexlab{a}}.
\newblock Version 3, September 22, 2026.

\bibitem[Wang et~al.(2026{\natexlab{b}})Wang, Zhu, Zhang, Wang, Zhu, Zhao, Ni,
  Wang, Huang, Chen, Zhou, Qin, Shi, Li, Xiao, Chen, and Lu]{drivegen3d}
Weijie Wang, Jiagang Zhu, Zeyu Zhang, Xiaofeng Wang, Zheng Zhu, Guosheng Zhao,
  Chaojun Ni, Haoxiao Wang, Guan Huang, Xinze Chen, Yukun Zhou, Wenkang Qin,
  Duochao Shi, Haoyun Li, Yicheng Xiao, Donny~Y. Chen, and Jiwen Lu.
\newblock {DriveGen3D: Boosting Feed-Forward Driving Scene Generation with
  Efficient Video Diffusion}.
\newblock In \emph{Proceedings of the IEEE International Conference on
  Multimedia and Expo (ICME)}, 2026{\natexlab{b}}.

\bibitem[Wang et~al.(2024{\natexlab{a}})Wang, Zhu, Huang, Chen, Zhu, and
  Lu]{drivedreamer}
Xiaofeng Wang, Zheng Zhu, Guan Huang, Xinze Chen, Jiagang Zhu, and Jiwen Lu.
\newblock {DriveDreamer: Towards Real-world-driven World Models for Autonomous
  Driving}.
\newblock In \emph{Proceedings of the European Conference on Computer Vision
  (ECCV)}, pages 55--72, 2024{\natexlab{a}}.

\bibitem[Wang et~al.(2024{\natexlab{b}})Wang, He, Fan, Li, Chen, and
  Zhang]{drivewm}
Yuqi Wang, Jiawei He, Lue Fan, Hongxin Li, Yuntao Chen, and Zhaoxiang Zhang.
\newblock {Driving into the Future: Multiview Visual Forecasting and Planning
  with World Model for Autonomous Driving}.
\newblock In \emph{Proceedings of the IEEE/CVF Conference on Computer Vision
  and Pattern Recognition (CVPR)}, pages 14749--14759, 2024{\natexlab{b}}.

\bibitem[Wen et~al.(2024)Wen, Zhao, Liu, Jia, Wang, Luo, Zhang, Wang, Sun, and
  Zhang]{panacea}
Yuqing Wen, Yucheng Zhao, Yingfei Liu, Fan Jia, Yanhui Wang, Chong Luo, Chi
  Zhang, Tiancai Wang, Xiaoyan Sun, and Xiangyu Zhang.
\newblock {Panacea: Panoramic and Controllable Video Generation for Autonomous
  Driving}.
\newblock In \emph{Proceedings of the IEEE/CVF Conference on Computer Vision
  and Pattern Recognition (CVPR)}, pages 6903--6913, 2024.

\bibitem[Wu et~al.(2026)Wu, Liu, Meng, Liu, Weng, Qian, Yang, and
  Xie]{gemlidar}
Yang Wu, Zhaojiang Liu, Qiang Meng, Youquan Liu, Renliang Weng, Jianjun Qian,
  Jian Yang, and Jin Xie.
\newblock {GEM: Generating LiDAR World Model via Deformable Mamba}.
\newblock \emph{arXiv preprint arXiv:2605.07326}, 2026.

\bibitem[Wu et~al.(2024)Wu, Ni, Wang, Guo, Chen, Lu, Dai, and Xiong]{holodrive}
Zehuan Wu, Jingcheng Ni, Xiaodong Wang, Yuxin Guo, Rui Chen, Lewei Lu, Jifeng
  Dai, and Yuwen Xiong.
\newblock {HoloDrive: Holistic 2D--3D Multi-Modal Street Scene Generation for
  Autonomous Driving}.
\newblock \emph{arXiv preprint arXiv:2412.01407}, 2024.

\bibitem[Xiong et~al.(2023)Xiong, Ma, Wang, and Urtasun]{ultralidar}
Yuwen Xiong, Wei-Chiu Ma, Jingkang Wang, and Raquel Urtasun.
\newblock {Learning Compact Representations for LiDAR Completion and
  Generation}.
\newblock In \emph{Proceedings of the IEEE/CVF Conference on Computer Vision
  and Pattern Recognition (CVPR)}, pages 1074--1083, 2023.

\bibitem[Ye et~al.(2026{\natexlab{a}})Ye, Wang, Ni, Huang, Zhao, Li, Li, Li,
  Lv, Liu, Cao, Li, Deng, Mei, Wang, Chen, Zhou, Wang, Chang, Li, Zhou, Ye,
  Liu, and Zhu]{gigaworldpolicy}
Angen Ye, Boyuan Wang, Chaojun Ni, Guan Huang, Guosheng Zhao, Hao Li, Hengtao
  Li, Jie Li, Jindi Lv, Jingyu Liu, Min Cao, Peng Li, Qiuping Deng, Wenjun Mei,
  Xiaofeng Wang, Xinze Chen, Xinyu Zhou, Yang Wang, Yifan Chang, Yifan Li,
  Yukun Zhou, Yun Ye, Zhichao Liu, and Zheng Zhu.
\newblock {GigaWorld-Policy: An Efficient Action-Centered World--Action Model}.
\newblock \emph{arXiv preprint arXiv:2603.17240}, 2026{\natexlab{a}}.

\bibitem[Ye et~al.(2026{\natexlab{b}})Ye, Li, Ji, Cai, He, Yan, Zhao, Chen,
  Liu, Cui, and Li]{infiniverse}
Xiaoyu Ye, Leheng Li, Xinyu Ji, Yingjie Cai, Hongda He, Xu Yan, Guanyi Zhao,
  Ying-Cong Chen, Bingbing Liu, Shuguang Cui, and Zhen Li.
\newblock {InfiniVerse: Occupancy Guided Unbounded Scene Generation for
  Autonomous Driving}.
\newblock \emph{arXiv preprint arXiv:2606.31109}, 2026{\natexlab{b}}.

\bibitem[Yuan et~al.(2026)Yuan, Yin, Li, Huang, Yang, and Yuan]{helios}
Shenghai Yuan, Yuanyang Yin, Zongjian Li, Xinwei Huang, Xiao Yang, and Li Yuan.
\newblock {Helios: Real Real-Time Long Video Generation Model}.
\newblock \emph{arXiv preprint arXiv:2603.04379}, 2026.

\bibitem[Zhang et~al.(2023)Zhang, Rao, and Agrawala]{controlnet}
Lvmin Zhang, Anyi Rao, and Maneesh Agrawala.
\newblock {Adding Conditional Control to Text-to-Image Diffusion Models}.
\newblock In \emph{Proceedings of the IEEE/CVF International Conference on
  Computer Vision (ICCV)}, pages 3836--3847, 2023.

\bibitem[Zhang et~al.(2024{\natexlab{a}})Zhang, Xiong, Yang, Casas, Hu, and
  Urtasun]{copilot4d}
Lunjun Zhang, Yuwen Xiong, Ze Yang, Sergio Casas, Rui Hu, and Raquel Urtasun.
\newblock {Copilot4D: Learning Unsupervised World Models for Autonomous Driving
  via Discrete Diffusion}.
\newblock In \emph{Proceedings of the International Conference on Learning
  Representations (ICLR)}, 2024{\natexlab{a}}.

\bibitem[Zhang et~al.(2024{\natexlab{b}})Zhang, Gong, Xiong, Ye, Li, Tan, Wang,
  Huang, Wu, and Wang]{bevworld}
Yumeng Zhang, Shi Gong, Kaixin Xiong, Xiaoqing Ye, Xiaofan Li, Xiao Tan, Fan
  Wang, Jizhou Huang, Hua Wu, and Haifeng Wang.
\newblock {BEVWorld: A Multimodal World Simulator for Autonomous Driving via
  Scene-Level BEV Latents}.
\newblock \emph{arXiv preprint arXiv:2407.05679}, 2024{\natexlab{b}}.

\bibitem[Zhao et~al.(2025)Zhao, Wang, Zhu, Chen, Huang, Bao, and
  Wang]{drivedreamer2}
Guosheng Zhao, Xiaofeng Wang, Zheng Zhu, Xinze Chen, Guan Huang, Xiaoyi Bao,
  and Xingang Wang.
\newblock {DriveDreamer-2: LLM-Enhanced World Models for Diverse Driving Video
  Generation}.
\newblock In \emph{Proceedings of the AAAI Conference on Artificial
  Intelligence}, pages 10412--10420, 2025.

\bibitem[Zhao et~al.(2026)Zhao, Wang, Wang, Zhu, Yu, Huang, Zai, Jiao, Xue,
  Wang, Yang, Zhu, and Wang]{udd}
Guosheng Zhao, Yaozeng Wang, Xiaofeng Wang, Zheng Zhu, Tingdong Yu, Guan Huang,
  Yongchen Zai, Ji Jiao, Changliang Xue, Xiaole Wang, Zhen Yang, Futang Zhu,
  and Xingang Wang.
\newblock {UniDriveDreamer: A Single-Stage Multimodal World Model for
  Autonomous Driving}.
\newblock In \emph{Proceedings of the European Conference on Computer Vision
  (ECCV)}, pages 360--377, 2026.

\bibitem[Zhou et~al.(2026{\natexlab{a}})Zhou, Jia, Zhang, Li, Zhang, Feng, Sun,
  Wong, You, and Yan]{lagen}
Sizhuo Zhou, Xiaosong Jia, Fanrui Zhang, Junjie Li, Juyong Zhang, Yukang Feng,
  Jianwen Sun, Songbur Wong, Junqi You, and Junchi Yan.
\newblock {LaGen: Towards Autoregressive LiDAR Scene Generation}.
\newblock In \emph{Proceedings of the European Conference on Computer Vision
  (ECCV)}, pages 558--577, 2026{\natexlab{a}}.

\bibitem[Zhou et~al.(2026{\natexlab{b}})Zhou, Jia, Zhang, Li, Li, Wang, Feng,
  Hong, Zhang, Liao, He, Zhang, and Yan]{lifi}
Sizhuo Zhou, Xiaosong Jia, Fanrui Zhang, Qifeng Li, Junjie Li, Zirui Wang,
  Yukang Feng, Yu Hong, Shaofeng Zhang, Wenlong Liao, Tao He, Juyong Zhang, and
  Junchi Yan.
\newblock {LiFi: LiDAR Generation from Multi-View Images via Geometric and
  Semantic Collaborative Guidance}.
\newblock \emph{arXiv preprint arXiv:2610.19786}, 2026{\natexlab{b}}.

\bibitem[Zyrianov et~al.(2022)Zyrianov, Zhu, and Wang]{lidargen}
Vlas Zyrianov, Xiyue Zhu, and Shenlong Wang.
\newblock {Learning to Generate Realistic LiDAR Point Clouds}.
\newblock In \emph{Proceedings of the European Conference on Computer Vision
  (ECCV)}, pages 17--35, 2022.

\bibitem[Zyrianov et~al.(2025)Zyrianov, Che, Liu, and Wang]{lidardm}
Vlas Zyrianov, Henry Che, Zhijian Liu, and Shenlong Wang.
\newblock {LidarDM: Generative LiDAR Simulation in a Generated World}.
\newblock In \emph{Proceedings of the IEEE International Conference on Robotics
  and Automation (ICRA)}, 2025.

\end{thebibliography}
